%% file: main.tex
\documentclass[11pt,a4paper,logo,onecolumn]{googledeepmind}
\usepackage[numbers,sort&compress]{natbib}
\usepackage{placeins,wrapfig}
\input{preamble}

\newcommand{\reportlogo}{\includegraphics[width=90pt]{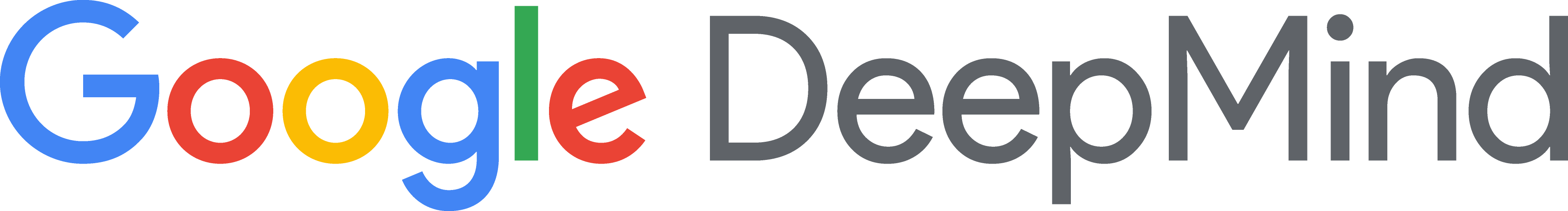}}
\definecolor{linkblue}{HTML}{245AB3}
\usepackage[unicode,colorlinks,allcolors=linkblue,breaklinks]{hyperref}
\usepackage[hang]{footmisc}
\usepackage[unicode,colorlinks,allcolors=linkblue,breaklinks]{hyperref}
\usepackage[capitalise,noabbrev]{cleveref}

\makeatletter
\newsavebox{\CrossbowPageFootnotes}
\renewcommand{\footnotelayout}{\advance\rightskip by 2em\relax}

\newcommand{\CrossbowCollectFootnotes}{%
  \global\setbox\CrossbowPageFootnotes=\box\footins
}
\IfFormatAtLeastTF{2025-06-01}
  {\AddToHook{build/column/before}{\CrossbowCollectFootnotes}}
  {\AddToHook{cmd/@makecol/before}{\CrossbowCollectFootnotes}}
\AddToHook{shipout/after}{\global\setbox\CrossbowPageFootnotes=\box\voidb@x}

\let\CrossbowGrayFooterRule\footrule
\renewcommand{\footrule}{%
  \ifvoid\CrossbowPageFootnotes\CrossbowGrayFooterRule\fi
}
\newcommand{\CrossbowFooterNotes}{%
  \ifvoid\CrossbowPageFootnotes\else
    \raisebox{0pt}[0pt][0pt]{%
      \vbox{%
        \CrossbowGrayFooterRule
        \kern4pt
        \nointerlineskip
        \copy\CrossbowPageFootnotes
      }%
    }%
  \fi
}
\renewcommand{\firstpagenote}{\CrossbowFooterNotes}
\makeatother
\usepackage[capitalise,noabbrev]{cleveref}

\title{CROSSB\TargetIcon{}W: Efficient Cross-gated 4D Representation Refinement Built On Frozen Weights for High-Resolution Reconstruction}
\author[1,2]{Jisang Han\textsuperscript{1,2*}}
\author[1]{Pedro Vélez\textsuperscript{1}}
\author[1]{Mehdi S. M. Sajjadi\textsuperscript{1}}
\author[2]{Seungryong Kim\textsuperscript{2}}
\author[1]{Thiemo Alldieck\textsuperscript{1}}
\affil[1]{\textsuperscript{1}Google DeepMind}
\affil[2]{\textsuperscript{2}KAIST AI}

\hypersetup{
  pdftitle={CROSSBOW: Efficient Cross-gated 4D Representation Refinement Built On Frozen Weights for High-Resolution Reconstruction},
  pdfauthor={Jisang Han, Pedro Vélez, Mehdi S. M. Sajjadi, Seungryong Kim, Thiemo Alldieck},
  pdfsubject={High-resolution 3D and 4D reconstruction},
  bookmarksnumbered=true,
}
\newcommand{\ie}{\emph{i.e.}\xspace}

\input{sec/0_abstract}

\begin{document}
\maketitle
\begingroup
  \renewcommand{\thefootnote}{*}
  \footnotetext[1]{Work was done during an internship at Google DeepMind.}
\endgroup
\input{sec/1_intro}
\input{sec/2_relwork}
\input{sec/3_method}
\input{sec/4_experiment}
\input{sec/6_conclusion}

\clearpage
\Needspace{10\baselineskip}
\begingroup
\small
\interlinepenalty=10000
\pdfbookmark[1]{References}{paper-references}
\bibliographystyle{splncs04}
\bibliography{main}
\endgroup
\input{sec/appendix}
\end{document}

%% file: preamble.tex
\newcommand{\TargetIcon}{\raisebox{-0.1em}{\begin{tikzpicture}[x=1em,y=1em]\draw[line width=0.08em] (0.5,0.5) circle (0.45);\draw[line width=0.06em] (0.5,0.5) circle (0.25);\fill (0.5,0.5) circle (0.1);\end{tikzpicture}}}

\usepackage{tikz,hhline,xspace}
\usepackage{multirow}

\newcommand{\cmark}{\textcolor{black}{\ding{51}}}
\newcommand{\xmark}{\textcolor{white!60!black}{\ding{55}}}
\usepackage{adjustbox}
\definecolor{lightpurblue}{RGB}{239, 245, 255}
\definecolor{midpurblue}{RGB}{205, 227, 255}
\definecolor{lightgraybest}{RGB}{249, 249, 249}
\definecolor{lightgreen}{RGB}{235, 255, 240}
\definecolor{midgreen}{RGB}{233, 253, 237}
\definecolor{lightred}{RGB}{254, 240, 236}
\newcommand{\best}[1]{\cellcolor{midpurblue}{#1}}
\newcommand{\secondbest}[1]{\cellcolor{lightpurblue}{#1}}
\newcommand{\thirdbest}[1]{\cellcolor{lightgraybest}{#1}}

\newcommand{\name}{\textup{\textsc{D4RT}}\xspace}

\usepackage{algorithm,listings}

\definecolor{arrowcomment}{HTML}{137333}  %
\definecolor{arrowkeyword}{HTML}{1967D2}  %
\definecolor{arrowlib}{HTML}{8430CE}      %
\definecolor{arrowours}{HTML}{C5221F}     %
\definecolor{arrowbase}{HTML}{007B83}     %
\definecolor{arrowbg}{HTML}{F8F9FA}       %
\providecommand{\arrowcodefont}{\ttfamily}
\lstdefinestyle{arrow}{
  language=Python,
  basicstyle=\arrowcodefont\fontsize{7.0pt}{8.5pt}\selectfont,
  commentstyle=\color{arrowcomment},
  keywordstyle=\color{arrowkeyword}\bfseries,
  keywordstyle=[2]\color{arrowlib},
  keywordstyle=[3]\color{arrowours}\bfseries,
  keywordstyle=[4]\color{arrowbase},
  morekeywords=[2]{nn,Module,LayerNorm,MultiheadAttention,Parameter,Linear,
    ModuleDict,AdamW,zeros,tanh,cat,resize,no_grad,freeze},
  morekeywords=[3]{ARROW,GatedCrossAttention,CROSSBOW},
  morekeywords=[4]{tokenize,blocks,readout,decode,patch_tokens},
  backgroundcolor=\color{arrowbg},
  xleftmargin=5pt,
  framexleftmargin=5pt,
  xrightmargin=5pt,
  framexrightmargin=5pt,
  framextopmargin=4pt,
  framexbottommargin=4pt,
  columns=fullflexible,
  keepspaces=true,
  mathescape=true,
  showstringspaces=false,
  literate={->}{{$\rightarrow$}}2,
  aboveskip=6pt,
  belowskip=2pt,
}

\definecolor{inject}{HTML}{B1CF79}
\definecolor{extract}{HTML}{7FA6F1}

\newcommand{\colorblock}[2][extract]{%
  \tikz[baseline=(word.base)]{%
    \node[
      rounded corners=2pt,
      fill=#1!75,
      draw=black!80,
      line width=0.75pt,
      inner xsep=3pt,
      inner ysep=0.5pt,
      text height=\ht\strutbox, %
      text depth=\dp\strutbox,  %
      outer sep=0pt,
      text=black
    ] (word) {#2};%
  }%
}

\newcommand{\cone}{\raisebox{-0.15ex}{\scalebox{1.25}{\ding{182}}}}
\newcommand{\ctwo}{\raisebox{-0.15ex}{\scalebox{1.25}{\ding{183}}}}
\newcommand{\cthree}{\raisebox{-0.15ex}{\scalebox{1.25}{\ding{184}}}}

\newcommand{\arrow}{\textup{\textsc{Crossbow}}\xspace}

\def \dycheck {Dycheck\xspace}
\def \scannet {ScanNet\xspace}
\def \sintel {Sintel\xspace}
\def \tum {TUM-Dynamics\xspace}
\def \bonn {Bonn\xspace}

%% file: sec/0_abstract.tex
\begin{abstract}
Recovering fine geometric detail such as thin structures and sharp object boundaries from videos remains a key challenge for feed-forward 3D and 4D reconstruction models. Reconstruction quality is ultimately bounded by representation quality: No decoder can recover fine details that were never captured by the encoder, regardless of query density.
We introduce \arrow{}, an efficient, lightweight adapter that refines the representation of a frozen, pretrained reconstruction model and thereby enabling fine-grained high-resolution reconstruction. Our core innovation is to decouple high-resolution spatial detail from multi-frame reasoning, by injecting features from a frozen 2D foundation model into intermediate encoder blocks.  This enables the frozen decoder to read out sharp, high-resolution geometry without costly retraining and bypassing the need for scarce and expensive high-resolution 3D and 4D data. Applied to D4RT and without additional high-resolution supervision, \arrow{} improves video depth and point map accuracy, yielding remarkably sharp geometry that recovers thin structures, separates visually similar surfaces, and delineates clean object boundaries against the sky.
\vspace{5pt}

Project page: \url{https://crossbow-paper.github.io/}
\end{abstract}

%% file: sec/1_intro.tex
\section{Introduction}
\label{sec:intro}

\begin{wrapfigure}[24]{r}{.46\textwidth}
\centering
\vspace{-12pt}

\includegraphics[width=\linewidth]{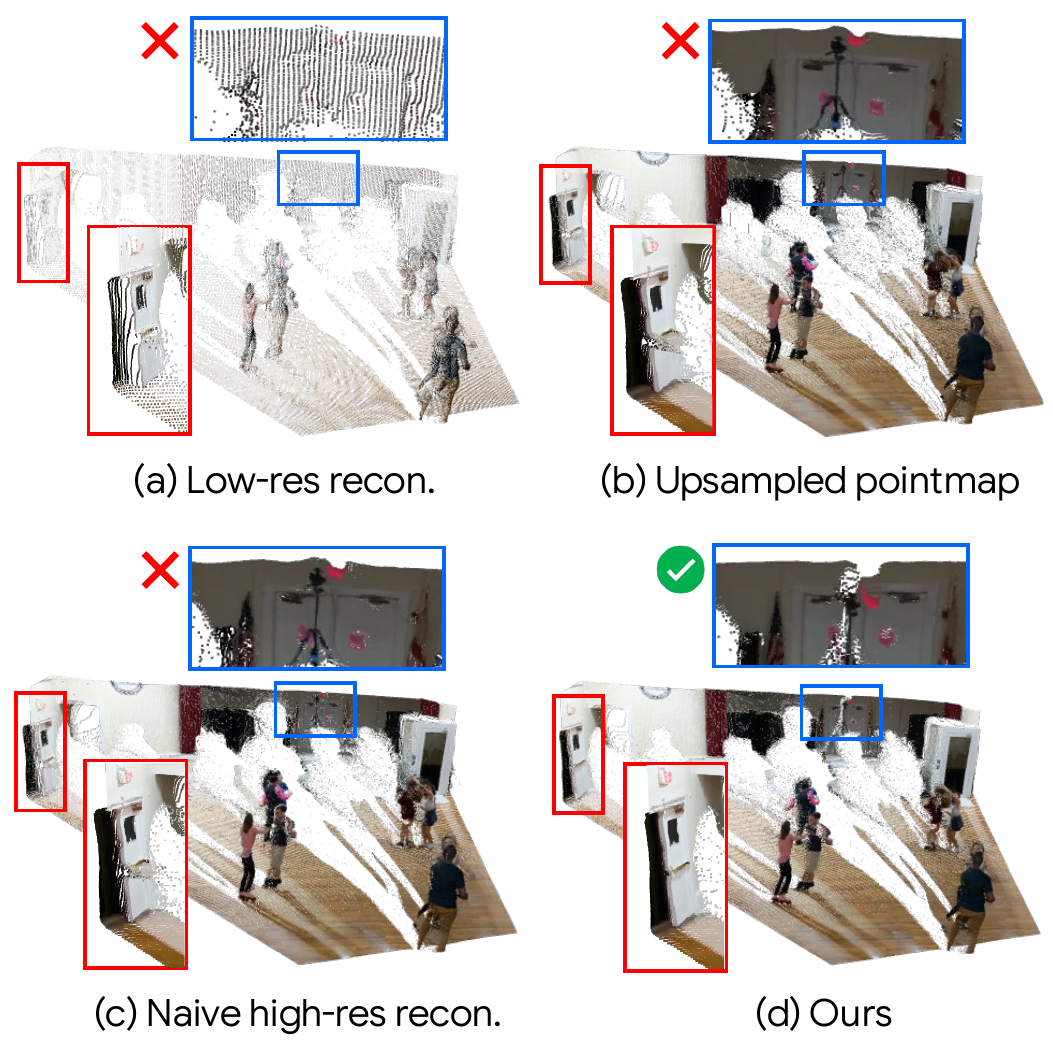}

\caption{\textbf{Motivation.} With D4RT~\cite{zhang2026efficiently}, upsampling a low-resolution reconstruction (b) and decoding directly at high resolution (c) yield nearly identical results: both lose fine geometric detail (\textcolor{red}{red boxes}) and fail to recover the depth of thin structures (\textcolor{blue}{blue boxes}).
In contrast, \arrow{} recovers both the detail and the thin structures using the same frozen decoder (d).}
\label{fig:motivation}

\end{wrapfigure}

Reconstructing 3D and 4D scene geometry alongside camera motion from images and videos is a fundamental problem in computer vision and graphics, with applications in autonomous navigation, robotics, and spatial computing.
Traditional approaches rely on structure-from-motion~\cite{schonberger2016structure}, visual SLAM~\cite{mur2015orb}, or per-scene optimization methods such as dynamic neural radiance fields~\cite{mildenhall2021nerf,pumarola2021d} and 4D Gaussian splatting~\cite{wu20244d}.
While these methods can produce high-quality reconstructions, they require dense view coverage and expensive optimization for every scene, often failing under sparse views, fast motion, or complex non-rigid deformation.
Feed-forward 3D and 4D reconstruction models~\cite{wang2024dust3r,wang2025vggt,wang2026vggtomega,keetha2026mapanything,xiao2025spatialtrackerv2,zhang2026efficiently} have recently emerged as a powerful alternative.
Despite their architectural differences, they share a common structure, in which an encoder maps the input frames to a latent scene representation and a decoder reads the geometry out of it.
These models predict depth, point maps, and camera poses in a single forward pass even from few-shot views, achieving strong results across a wide range of reconstruction tasks.

However, existing feed-forward reconstruction models remain severely limited in encoder spatial resolution, struggling to capture fine detail.
In transformer-based architectures, the total number of tokens grows with both spatial resolution and the number of views, and the cost of global self-attention in the encoder scales quadratically with this number. For manageable token count and attention, this forces the encoders to aggressively downsample every input frame to a coarse grid before tokenization~\cite{wang2024dust3r,wang2025vggt,wang2026vggtomega,keetha2026mapanything,xiao2025spatialtrackerv2,zhang2026efficiently}. As a result, when deployed on high-resolution reconstruction, fine geometric structures such as thin cables, tree branches, fingers, and sharp silhouettes collapse into blurred surfaces or noisy point clouds.
Making matters worse, high-resolution ground truth for dynamic scenes is extremely scarce, so simply retraining these models at higher resolution is not a viable path.

To alleviate these issues and produce high-resolution outputs from coarse tokens, recent models such as D4RT~\cite{zhang2026efficiently} employ coordinate-based decoders that query the latent scene representation at arbitrary continuous pixel coordinates.
However, the decoder cannot recover this missing detail, as it can only read out what the encoder has captured.
Even when queried at arbitrary continuous coordinates, it derives every output from the same low-resolution encoder features.
\textit{If a thin structure is not captured in these features, the decoder has no way to recover it.} As shown in \cref{fig:motivation}, reconstructing directly at high resolution (c) gives almost the same result as upsampling a low-resolution reconstruction (b), and both fail to recover the geometry in the red boxes and the depth of thin structures in the blue box.
This echoes earlier findings in implicit 3D reconstruction, where decoders can be queried at arbitrary locations yet fail to retain details present in the input when the encoder representation is too coarse, and retaining them required spatially richer encoder features~\cite{chibane2020implicit,peng2020convolutional,saito2020pifuhd}.

This suggests that the resolution bottleneck lies in the encoder rather than the decoder.
Yet making the encoder itself operate at high resolution is impractical, due to the quadratic cost of attention and the scarcity of high-resolution supervision.
Our key observation is that the encoder does not need to extract the missing detail on its own; the detail can instead be supplied from outside.
The high-frequency evidence for fine structures is local to each frame, so it can be extracted from each frame independently, at a cost that grows only linearly with the number of frames.
Meanwhile, the encoder continues to reason jointly over all frames at its working resolution.
Moreover, such per-frame features are readily available: 2D vision foundation models such as DINOv3~\cite{simeoni2025dinov3} already provide rich, spatially detailed features at high resolution.

Based on these observations, we introduce \textbf{\arrow{}} (\textbf{Cross}-gated 4D Representation Refinement \textbf{B}uilt \textbf{O}n Frozen \textbf{W}eights for High-Resolution Reconstruction), a lightweight adapter that refines the encoder features of a frozen 3D/4D reconstruction model.
Crucially, refining a frozen encoder for a frozen decoder is non-trivial. Since naive feature injection perturbs the pre-trained 4D latent space, we first deconstruct the encoder across depth, revealing early semantic, intermediate geometric, and late readout blocks. Guided by this analysis, \arrow{} extracts multi-layer features from each high-resolution frame with a frozen 2D foundation model and injects them into several intermediate blocks of the frozen encoder through frame-wise gated cross-attention, after which the remaining encoder layers share the added detail across views and frames.
To prevent abrupt manifold perturbation, each injection is modulated by a learnable, zero-initialized cross-gate that selectively regulates how much fine-grained 2D detail is admitted, ensuring the model smoothly adapts from its pre-trained state.
Only the adapter is trained, and it does not require additional high-resolution supervision.
Since the refined features stay in the representation space that the decoder was trained on, the same frozen decoder can directly produce sharp, high-resolution depth and point maps (\cref{fig:motivation}d).

We develop and analyze \arrow{} primarily on D4RT~\cite{zhang2026efficiently}, and further apply it to VGGT~\cite{wang2025vggt} and VGGT-$\Omega$~\cite{wang2026vggtomega}.
On all three models, our method improves depth and point map accuracy, recovers thin structures that the base models miss, and produces more complete geometry, all while training only a small adapter.

In summary, our contributions are as follows.
\begin{itemize}
    \item We show that the resolution of feed-forward 3D/4D reconstruction models is limited by the \emph{encoder} representations rather than by the decoder.
    \item We propose \arrow{}, a lightweight adapter that injects high-resolution 2D features into the encoder of a frozen-reconstruction model, without additional high-resolution supervision.
    \item We show that \arrow{} improves three base models from two model families, remarkably recovering thin structures and more complete geometry.
\end{itemize}

%% file: sec/2_relwork.tex
\section{Related Work}
\label{sec:relwork}

\paragraph{Feed-forward 3D and 4D reconstruction.}
Classical pipelines recover geometry through structure-from-motion~\cite{schonberger2016structure} or visual SLAM~\cite{mur2015orb}, relying on iterative optimization that is costly and often brittle in challenging conditions.
DUSt3R~\cite{wang2024dust3r} showed that a transformer can directly regress point maps from an uncalibrated image pair, and MASt3R~\cite{leroy2024grounding} extended it with dense local features for matching.
VGGT~\cite{wang2025vggt} scaled this idea to many views with global attention, predicting cameras, depth, point maps, and tracks in a single forward pass, and it has been followed by models that further improve robustness, generality, and scale~\cite{wang2026pi,keetha2026mapanything,lin2025depth,wang2026vggtomega}.
For dynamic scenes, DDUSt3R~\cite{han2026enhancing} and MonST3R~\cite{zhang2025monst3r} adapt DUSt3R to moving content, SpatialTrackerV2~\cite{xiao2025spatialtrackerv2} jointly estimates depth, camera motion, and 3D tracks, and D4RT~\cite{zhang2026efficiently} predicts the 3D position of any point in space and time by querying a global scene representation.
Optimization-based systems such as MegaSaM~\cite{li2025megasam} remain strong on dynamic videos but depend on expensive test-time optimization.
All of these feed-forward models downsample their inputs before joint reasoning, and  \arrow{} is complementary to them, as it refines the representation of an existing model instead of replacing it.

\paragraph{Long-sequence and efficient reconstruction.}
Another line of work scales reconstruction along the temporal axis.
Streaming models keep a memory of past frames, in the form of a spatial memory~\cite{wang20253d,wu2026point3r,chen2025long3r}, a recurrent state~\cite{wang2025continuous}, or cached keys and values under causal attention~\cite{zhuo2026streaming}, and TTT3R~\cite{chen2026ttt3r} improves the length generalization of recurrent models without any retraining.
Other methods split long videos into overlapping chunks that are aligned afterwards~\cite{deng2025vggt}, reconstruct incrementally in sliding windows~\cite{liu2025slam3r}, or merge tokens to accelerate global attention~\cite{shen2025fastvggt}.
These methods increase the number of frames a model can handle, whereas \arrow{} increases the resolution at which each frame is represented.
Because \arrow{} processes each frame independently, its additional cost grows linearly with the sequence length, and the two directions could in principle be combined.

\paragraph{High-resolution reconstruction.}
Fine geometric detail calls for high-resolution evidence, while holistic reasoning over the scene is only affordable at a coarser resolution.
PIFuHD~\cite{saito2020pifuhd} addressed this tension for single-image human digitization, where a coarse level reasons holistically at low resolution and a fine level adds detail by observing the high-resolution image, and monocular depth methods similarly combine information across resolutions~\cite{miangoleh2021boosting,li2024patchfusion,bochkovskiy2025depth}.
HD-VGGT~\cite{chen2026hd} brings this idea to multi-view reconstruction, learning an image-guided feature upsampler~\cite{fu2024featup,wimmer2026anyup} and a refiner on top of a low-resolution VGGT, through large-scale training.
In these designs, the high-resolution image enters only after the backbone has completed its global reasoning, whereas \arrow{} injects high-resolution features into intermediate encoder blocks, so that the remaining layers reason about them jointly across views and frames.
\arrow{} also keeps the base encoder and decoder frozen and trains only a small adapter without high-resolution supervision.

%% file: sec/3_method.tex
\section{Method}
\label{sec:method}

Our goal is to adapt a pre-trained feed-forward reconstruction model such that it can recover fine geometry at the high resolution of its input and without retraining the model or supervising it at high resolution. We first review the models we build on (\cref{sec:prelim}) and explain why decoding them at high resolution is not enough (\cref{sec:motivation}). We then analyze how the encoder organizes geometry across its depth (\cref{sec:analysis}), which guides where and how \arrow{} refines the representation (\cref{sec:refinement}).

\begin{figure}[t]
\centering
\includegraphics[width=\textwidth]{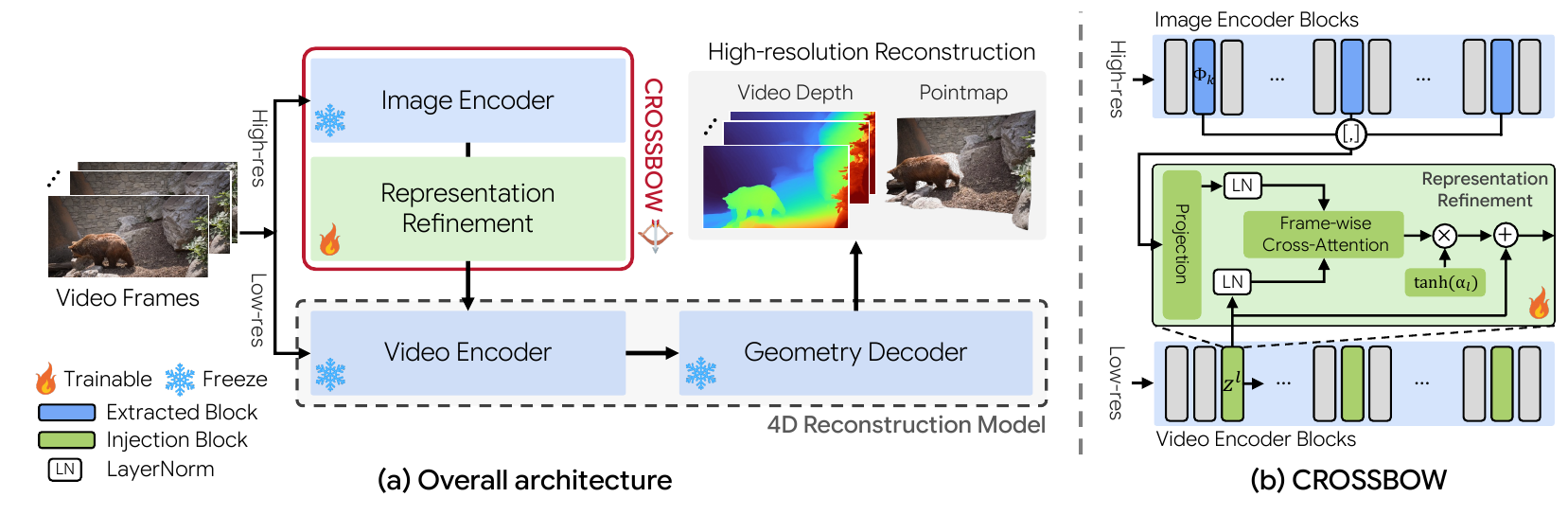}

\caption{\textbf{Overview of \arrow.}
(a) A frozen image encoder processes the high-resolution frames, and the representation refinement module injects the resulting features into the frozen video encoder of the reconstruction model, whose frozen geometry decoder then reads out high-resolution depth and point maps.
(b) Patch tokens from intermediate \colorblock[extract]{extracted blocks} of the image encoder are concatenated and projected to form keys and values.
At each \colorblock[inject]{injection block}, the block input attends to them within each frame, and the update is scaled by a zero-initialized gate $\tanh(\alpha_l)$ before entering the frozen block. Only the refinement module is trained. }
\label{fig:architecture}

\end{figure}

\subsection{Preliminaries}
\label{sec:prelim}

\paragraph{Feed-forward reconstruction models.}
Let $\mathcal{I}=\{I_t\}_{t=1}^{T}$ be a video or an image collection at its native resolution $H\times W$.
Feed-forward reconstruction models first downsample every frame to a working resolution $h\times w$ and split the resized frames $\tilde{\mathcal{I}}$ into patch tokens of size $p\times p$.
An encoder $\mathcal{E}$ composed of $L$ transformer blocks $\mathcal{B}_0,\dots,\mathcal{B}_{L-1}$ then processes these tokens,
\begin{equation}
\mathbf{z}^{l+1}=\mathcal{B}_l(\mathbf{z}^{l}), \qquad F=\mathcal{E}(\tilde{\mathcal{I}}),
\label{eq:encoder}
\end{equation}
where $\mathbf{z}^{l}$ denotes the tokens entering block $\mathcal{B}_l$ and $F$ is the resulting latent scene representation formed by the output tokens (e.g., $F=\mathbf{z}^{L}$). Finally a decoder $\mathcal{D}$ reads this representation and decodes it into actual geometry.

\paragraph{Decoders.}
Current models use one of two decoder designs.
Coordinate-based decoders, as in D4RT~\cite{zhang2026efficiently}, predict the 3D position of a single point, $\mathbf{P}=\mathcal{D}(\mathbf{q},F)$, by cross-attending from a query $\mathbf{q}$ into $F$.
The query encodes a continuous image coordinate $(u,v)\in[0,1]^2$ together with source, target, and camera timesteps, so the decoder can decode geometry at any resolution. Depth maps, point clouds, and camera parameters are then obtained by decoding such queries. Dense decoders, as in VGGT~\cite{wang2025vggt}, instead apply a convolutional DPT head~\cite{ranftl2021vision} to the token grids of several encoder layers and predict per-pixel depth and point maps at the working resolution, which are interpolated when a higher output resolution is needed. We adopt D4RT as our main base model and describe \arrow{} on it in the rest of this section, while its application to VGGT and VGGT-$\Omega$ is detailed in \cref{sec:experiments}.

\subsection{Motivation and Overview}
\label{sec:motivation}

\paragraph{High-resolution decoding versus upsampling.}
There are two ways to obtain a reconstruction at the native resolution. The first decodes at the working resolution and upsamples the result, $\hat{Y}_{\uparrow}=\mathcal{U}\big(\mathcal{D}_{h\times w}(F)\big)$, where $\mathcal{D}_{h\times w}(F)$ is the decoder output at resolution $h\times w$ and $\mathcal{U}$ is an upsampling operator. The second, available to coordinate-based decoders, decodes directly at the native resolution, $\hat{Y}=\mathcal{D}_{H\times W}(F)$.
Although the latter decodes at every native pixel, the two results are nearly indistinguishable (\cref{fig:motivation}b,c). The reason is that both are computed from the same representation $F$, which was encoded from low-resolution inputs. The decoder can only resolve geometry that $F$ represents, so decoding it more densely interpolates the same coarse information more finely rather than adding new detail. High-resolution reconstruction therefore calls for a better representation, not a denser readout.

\paragraph{Overview.}
\arrow{} refines the representation instead of the readout (\cref{fig:architecture}).
A frozen 2D vision foundation model $\Phi$ extracts features $G_t$ from each frame at a higher resolution than the working resolution, and a lightweight refinement module injects them into selected blocks of the frozen encoder, producing a refined representation:
\begin{equation}
\hat{F}=\mathcal{E}\big(\tilde{\mathcal{I}};\,\{G_t\}_{t=1}^{T}\big).
\label{eq:overview}
\end{equation}
The frozen decoder then reads $\hat{F}$ at the native resolution, $\hat{Y}=\mathcal{D}_{H\times W}(\hat{F})$.
Because \arrow{} starts as an identity mapping and all pre-trained weights stay fixed, $\hat{F}$ remains close to the representation space the decoder was trained on, which lets the decoder use the added detail without any fine-tuning.

\begin{figure}[t]
\centering
\includegraphics[width=\textwidth]{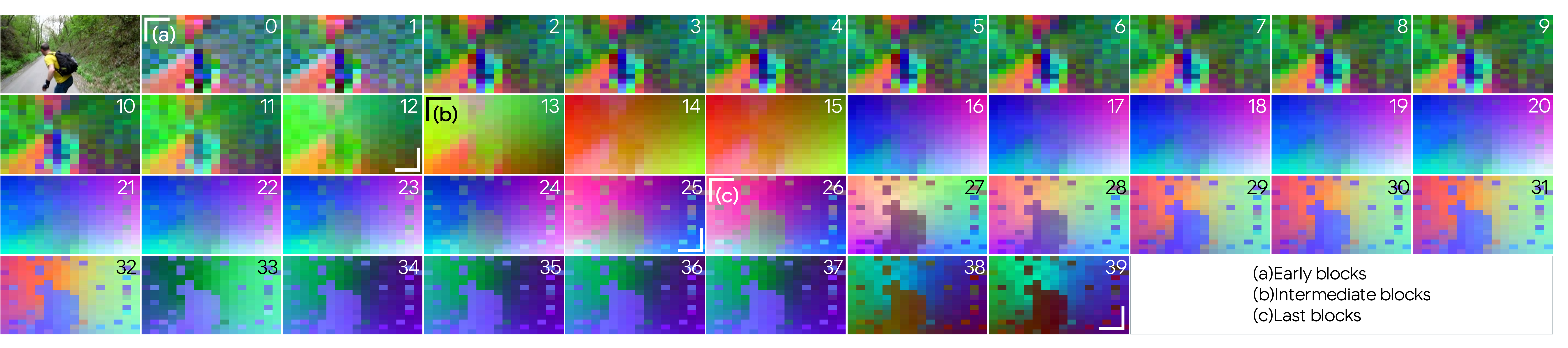}

\caption{\textbf{Deconstructing the 4D representation.}
PCA visualization of the tokens of one frame at every block of the 40-block D4RT encoder~\cite{zhang2026efficiently}, projected onto their first three principal components, with the input frame shown at the top left.
Early blocks (a) resemble semantic groupings, intermediate blocks (b) are pointmap-like, and the last blocks (c) become noisy.}
\label{fig:pca}

\end{figure}

\subsection{Deconstructing the 4D Representation}
\label{sec:analysis}

Since naive injection perturbs a frozen encoder-decoder pipeline, we first deconstruct how the 40-block encoder of D4RT, which interleaves frame-wise and global self-attention, organizes geometry across its blocks.
\cref{fig:pca} visualizes the tokens of every block by projecting them onto their first three principal components, revealing that the representation changes markedly from early to late blocks.
Early blocks group pixels much like a semantic segmentation, with regions of the same object or part sharing similar features.
Intermediate blocks resemble point maps, with features that vary smoothly with the 3D position of each pixel and change sharply at depth discontinuities.
The last blocks become noisy and spatially less coherent, possibly because they are specialized for the readout of the decoder.
In every block, fine structures are hardly visible, since each token summarizes a large image region, which suggesting that they are already missing from the latent representation.

These observations suggest that refinement cues are most useful in the intermediate blocks, where the encoder represents scene geometry most explicitly and the injected detail is added to a representation that is already geometric.
Following this analysis, we define two variants.
\arrow{}-S targets the core geometric stage by injecting features into three intermediate blocks, $\mathcal{L}=\{15,19,23\}$, while \arrow{}-L distributes nine injections across the whole encoder, $\mathcal{L}=\{3,7,11,\dots,35\}$, including the blocks of \arrow{}-S, adding capacity at the cost of more parameters.
In \cref{sec:ablation}, we test this hypothesis by placing three injections in early, intermediate, or late blocks, and \cref{sec:feature_analysis} analyzes how the refined representation differs from the original one.

\subsection{4D Representation Refinement}
\label{sec:refinement}

\arrow{} consists of a high-resolution feature extractor $\Phi$ and gated cross-attention layers inserted at the injection blocks $\mathcal{L}$ (\cref{fig:architecture}b).

\paragraph{High-resolution features.}
We resize each original frame $I_t$ to $H'\times W'$, which is larger than the working resolution, and process the resized frame $I'_t$ independently with a frozen DINOv3 ViT-L/16~\cite{simeoni2025dinov3}.
To combine low-level and higher-level cues, we take the patch tokens of three of its blocks, $\mathcal{K}=\{7,15,23\}$\footnote{We index blocks from 0 for both DINOv3 and D4RT.}, and discard the class and register tokens~\cite{darcet2024vision}, which do not correspond to image locations.
The tokens from these blocks are concatenated along the channel dimension and linearly projected,
\begin{equation}
G_t=\big[\Phi_{7}(I'_t),\,\Phi_{15}(I'_t),\,\Phi_{23}(I'_t)\big]\,\mathrm{W}_p\in\mathbb{R}^{M\times d},
\label{eq:feature}
\end{equation}
where $\Phi_k(I'_t)\in\mathbb{R}^{M\times C}$ are the $M=H'W'/16^2$ patch tokens of block $k$, $[,]$ denotes channel-wise concatenation, and $\mathrm{W}_p\in\mathbb{R}^{3C\times d}$ is a learned projection with $d=768$.

\paragraph{Gated cross-attention.}
At each injection block $l\in\mathcal{L}$, the tokens of every frame attend to the high-resolution features of that frame before entering the block,
\begin{equation}
\mathbf{z}^{l}_{t}\leftarrow\mathbf{z}^{l}_{t}+\tanh(\alpha_l)\,\mathrm{CA}\big(\mathrm{LN}(\mathbf{z}^{l}_{t}),\,\mathrm{LN}(G_t)\big),
\label{eq:injection}
\end{equation}
where $\mathbf{z}^{l}_{t}$ are the tokens of $\mathbf{z}^{l}$ associated with frame $t$, $\mathrm{CA}$ is multi-head cross-attention with queries from $\mathbf{z}^{l}_{t}$ and keys and values from $G_t$, $\mathrm{LN}$ denotes layer normalization, and $\alpha_l$ is a learnable scalar initialized to zero~\cite{alayrac2022flamingo}.
Since D4RT embeds the video with spatio-temporal patches spanning two consecutive frames~\cite{zhang2026efficiently}, the tokens covering frames $t$ and $t{+}1$ attend to the concatenated features $[G_t;G_{t+1}]$.
Because the frozen decoder is sensitive to representation drift, the zero-initialized cross-gate is critical: it preserves the pre-trained manifold at initialization, while each $\alpha_l$ learns to modulate how much high-resolution information to admit at its stage.
We restrict the cross-attention to the frames that each token covers and leave the exchange of the injected detail across the video to the frozen attention layers of the encoder, which already reason jointly over the scene.

\paragraph{Efficiency.}
Running the encoder itself at the resolution of the injected features, $H'\times W'$, would require global attention over all $N'=\frac{T}{2}\cdot\frac{H'W'}{p^2}$ tokens, whose cost grows quadratically with their number ($\mathcal{O}(N'^2)$).
\arrow{} instead adds one DINOv3 pass per frame and frame-wise cross-attention at a few blocks, both of which scale linearly with the number of frames, while the global attention of the encoder still operates at the working resolution.

%% file: sec/4_experiment.tex
\begin{figure}[t]
\centering

\includegraphics[width=\textwidth]{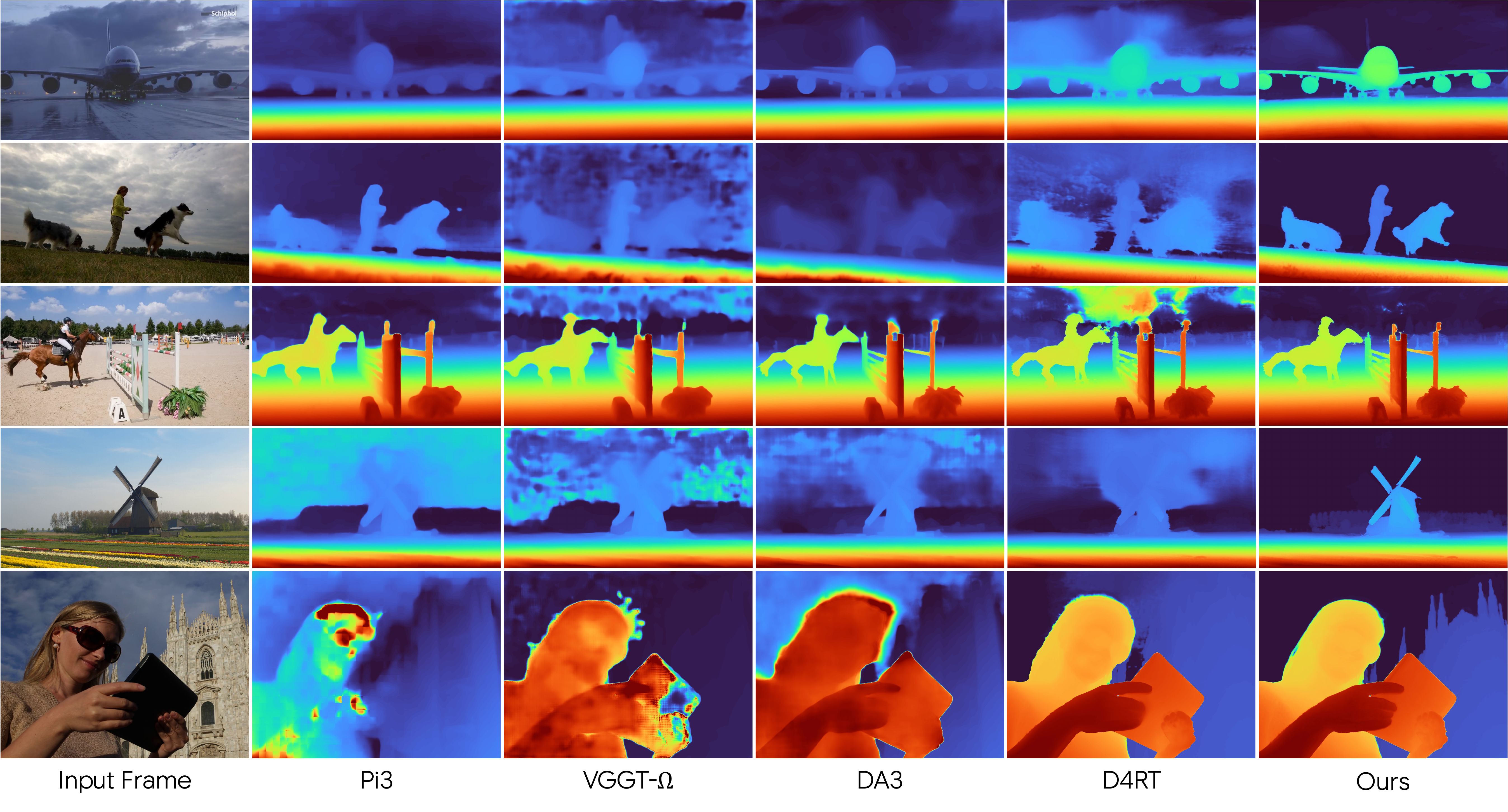}

\caption{\textbf{Video depth results.} Ours cleanly separates objects from similar backgrounds and captures sharp boundaries.}
\label{fig:qual_davis}

\end{figure}

\begin{figure}[t]
\centering
\includegraphics[width=\textwidth]{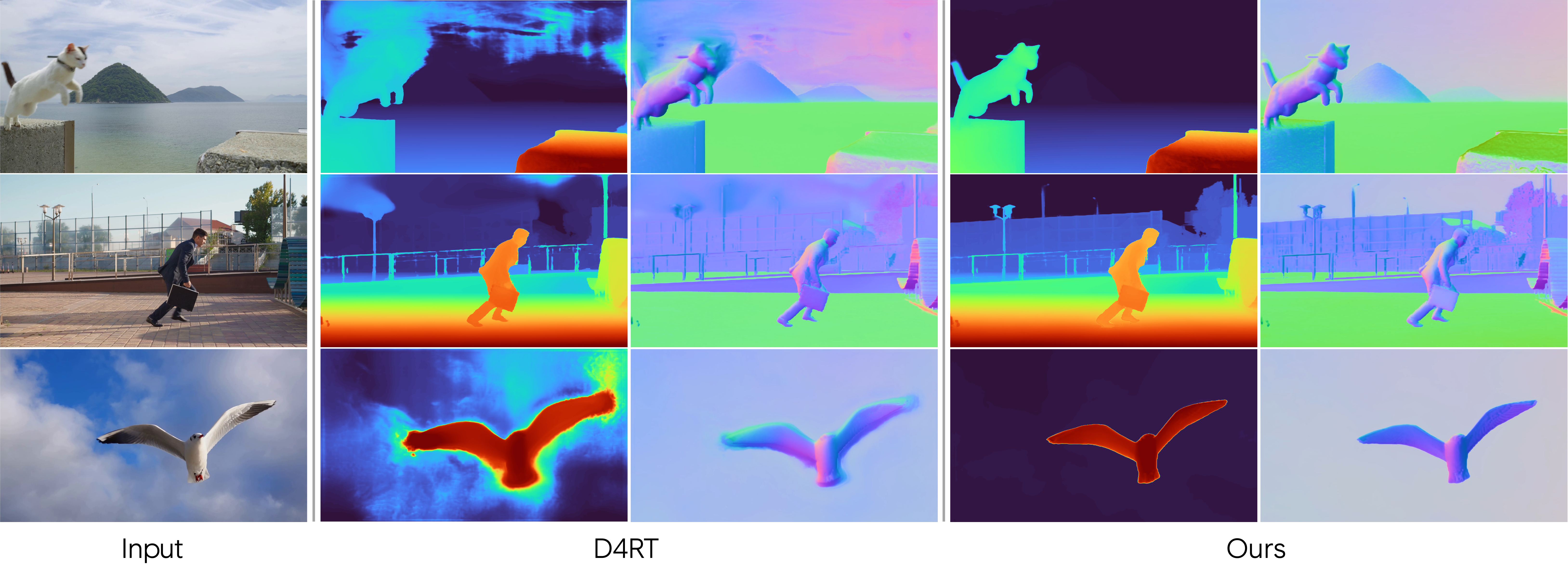}

\caption{\textbf{Qualitative comparison on in-the-wild videos.} We compare our baseline D4RT with Ours on video depth and surface normals.}

\label{fig:qual_bench}
\end{figure}

\begin{figure}[t]
\centering
\includegraphics[width=\textwidth]{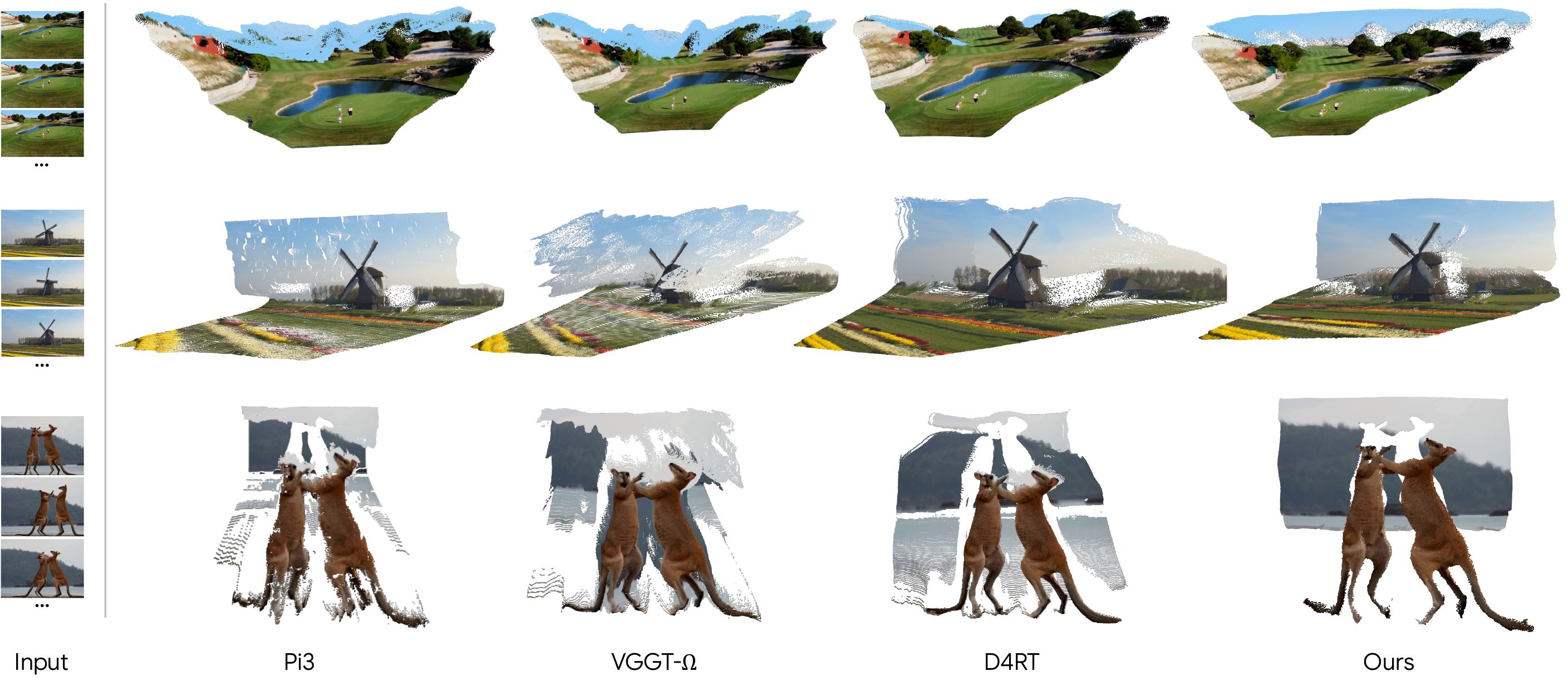}

\caption{\textbf{Pointmap results.} Ours produces more complete, coherent geometry with cleaner boundaries for thin and moving structures.}
\label{fig:qual_pointmap}

\end{figure}

\input{tables/origres_video_depth}

\section{Experiments}
\label{sec:experiments}

We evaluate \arrow{} on video depth and point map estimation on various benchmarks.
We first describe the setup (\cref{sec:setup}), then compare \arrow{} with feed-forward 3D/4D reconstruction models (\cref{sec:results}), ablate its design (\cref{sec:ablation}), and analyze the refined representation and efficiency (\cref{sec:feature_analysis}).

\subsection{Experimental Setup}
\label{sec:setup}

\paragraph{Implementation details.}
We build \arrow{} on top of pre-trained D4RT~\cite{zhang2026efficiently} with all its weights frozen, injecting features from an equally frozen DINOv3 ViT-L/16~\cite{simeoni2025dinov3}.
Only the projection $\mathrm{W}_p$, the cross-attention layers with their layer normalizations, and the gates are trained, which amounts to 20.8M parameters for \arrow{}-S and 57.6M for \arrow{}-L, compared to 1.2B parameters of D4RT.
We train both variants with the original supervision of D4RT for 100k iterations with a local batch size of 1, using the AdamW optimizer. The base encoder receives each clip at its working resolution of  $256\times256$, while we set $H'=512, W'=512$ for  DINOv3.
Training takes about 20 hours on eight TPUv4 chips. For all D4RT-based models, we use the default setup of D4RT.

\paragraph{Application to VGGT and VGGT-$\Omega$.}
We apply \arrow{} to both VGGT~\cite{wang2025vggt} and VGGT-$\Omega$~\cite{wang2026vggtomega} by injecting the DINOv3 features into blocks 4, 11, 17, and 23 of their encoders, the four blocks whose outputs are read by the dense prediction head, adding 17.1M trainable parameters. Both models are trained for 20k iterations on eight H100 GPUs following the training setup of D4RT, except that we use the original training objective of each model.

\paragraph{Benchmarks and metrics.}
We evaluate video depth on Sintel~\cite{butler2012naturalistic}, ScanNet~\cite{dai2017scannet}, TUM-Dynamics~\cite{sturm2012benchmark}, Bonn~\cite{palazzolo2019refusion}, Dycheck~\cite{gao2022monocular}, ETH3D~\cite{schops2017multi}, and 7-Scenes~\cite{shotton2013scene}, and point map estimation on Sintel, ScanNet, Dycheck, and 7-Scenes, following the evaluation protocol of D4RT~\cite{zhang2026efficiently}. All predictions are evaluated at the native resolution of each ground truth signal. Following D4RT, which in turn follows prior work~\cite{li2025megasam,wang2025continuous}, we align the predicted video depth to the ground truth with a single scale factor for the whole sequence (S) or with an additional shift (SS), and report the absolute relative error (AbsRel)~\cite{eigen2014depth}.
For point maps, we align the predicted and ground-truth point clouds by mean-shifting as in MegaSaM~\cite{li2025megasam} and report the mean L1 distance.
We additionally show qualitative results on DAVIS~\cite{perazzi2016benchmark} and in-the-wild videos, which provide no depth ground truth.

\subsection{Results}
\label{sec:results}

\paragraph{Quantitative results.}
\cref{tab:depth} compares \arrow{} with feed-forward reconstruction models. \arrow{}-L achieves the lowest average AbsRel under both alignments among all methods, and \arrow{}-S already improves the scale-aligned average of D4RT while training only 20.8M parameters. The gains are largest on benchmarks with fast non-rigid motion.

\Needspace{13\baselineskip}
\input{tables/arrow_extension}
On Sintel, \arrow{}-L reduces the point map error of D4RT by 7.6\%, from 0.844 to 0.780, and its depth AbsRel by 10\%, from 0.189 to 0.170, achieving the best results on both tasks. On Dycheck, it reduces AbsRel from 0.0594 to 0.0553. On TUM-Dynamics and 7-Scenes, both variants remain close to the base model, possibly because their frames are often affected by motion blur, which leaves little additional detail for \arrow{} to exploit. \cref{tab:arrow_application} shows that \arrow{} also improves both multi-view reconstruction models, reducing the average AbsRel of VGGT and VGGT-$\Omega$, and lowering their point map errors with only 17.1M trainable parameters.

\begin{wrapfigure}{r}{.495\textwidth}
\centering

\includegraphics[width=\linewidth]{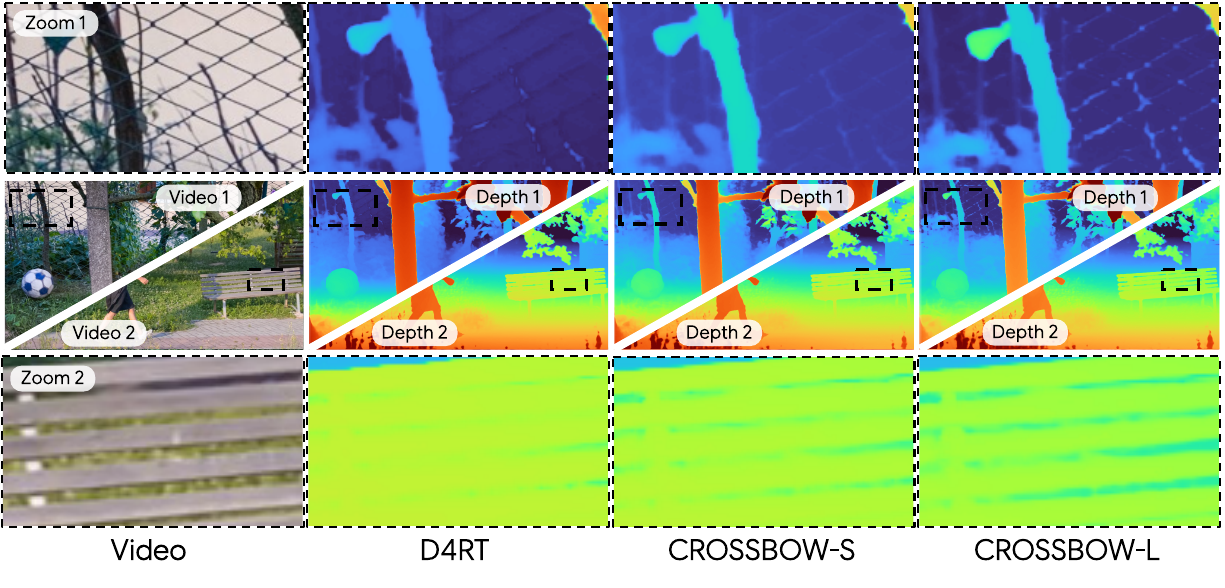}

\caption{\textbf{Qualitative improvements of \arrow{}.} \arrow{} improves thin and sharp structures.}
\label{fig:qual_improve}

\end{wrapfigure}
\paragraph{Qualitative results.}
\cref{fig:qual_improve} compares the video depth of D4RT and \arrow{} on the same inputs. Since both models share the \emph{same frozen decoder}, the sharper boundaries of \arrow{} come entirely from the refined representation. \cref{fig:qual_davis} compares \arrow{} with other feed-forward reconstruction models on in-the-wild videos and further compare with D4RT in \cref{fig:qual_bench}, which tend to over-smooth fine structures, blend foreground objects into the background, or produce noisy depth. Across scenes, \arrow{} produces sharper object boundaries and recovers thin structures that span \emph{only a few pixels}, such as landing gear of the airplane, fence poles, and the blades of windmill, which the other methods and D4RT blur into the background. In \cref{fig:qual_bench}, this improvement extends to both video depth and surface normals over D4RT, where \arrow{} cleanly separates the flying bird and cat from the background and resolves thin structures like the street railings. These details emerge even though \arrow{} is trained without any high-resolution supervision. \cref{fig:qual_pointmap} shows that these improvements carry over to the reconstructed point maps. Additional qualitative results are provided in the supplementary material and the \href{https://crossbow-paper.github.io/}{project page}.

\input{tables/ablation_finetune}

\subsection{Ablation Study}
\label{sec:ablation}

\paragraph{Training strategy.}
\cref{tab:finetune} compares \arrow{} with various training strategies on the same data. Fine-tuning only the decoder, with 143.5M parameters, increases the average depth error, which supports our claim that the decoder is not what limits the model. Fine-tuning the encoder (1.0B parameters) or all 1.2B parameters of D4RT improves it only to 0.0779 and 0.0794, which \arrow{}-S already outperforms with 20.8M trainable parameters. \arrow{}-L achieves the best average of 0.0754 and reduces the Sintel point map error from 0.844 to 0.780, with less than 5\% of the parameters of full fine-tuning. Unfreezing the decoder on top of \arrow{}-S raises the number of trainable parameters to 164.3M and improves point maps, but gives mixed results on video depth, suggesting that capacity is better spent on the representation than on the decoder.

\input{tables/ablation_integ}

\paragraph{Injection layers.} To verify our analysis in \cref{sec:analysis}, we compare injecting features into early ($\{3,7,11\}$), intermediate ($\{15,19,23\}$), or late ($\{27,31,35\}$) blocks (\cref{tab:abl_inj}). Intermediate injection yields the largest gain across all metrics, whereas early and late injections leave performance nearly unchanged. This confirms that geometric detail is best absorbed by intermediate blocks, rather than early semantic blocks or late decoder-specialized blocks.

\paragraph{Gated cross-attention.} Removing the zero-initialized gate so that features are injected at full strength from the start of training eliminates nearly all gains of intermediate injection (\cref{tab:abl_inj}). Without zero initialization, the cross-attention immediately perturbs the pre-trained representation, which the frozen encoder and decoder cannot recover from.

\paragraph{Resolution of the injected features.}
In \cref{tab:abl_res}, we vary the input resolution of DINOv3 to disentangle the impact of feature semantics from spatial resolution. Extracting features at the baseline resolution ($256\times256$) already improves over D4RT, showing that the DINOv3 features are complementary to the representation of D4RT. However, scaling to $512\times512$ yields the largest additional gain, demonstrating that the improvement is largely driven by higher-resolution spatial evidence. Because increasing the resolution further to $720\times720$ yields diminishing returns, we adopt $512\times512$ as our default.

\input{tables/efficiency_inference}

\Needspace{12\baselineskip}
\subsection{Analysis}
\label{sec:feature_analysis}

\Needspace{13\baselineskip}
\begin{wrapfigure}[13]{r}{.495\textwidth}
\centering
\vspace{-10pt}

\includegraphics[width=\linewidth]{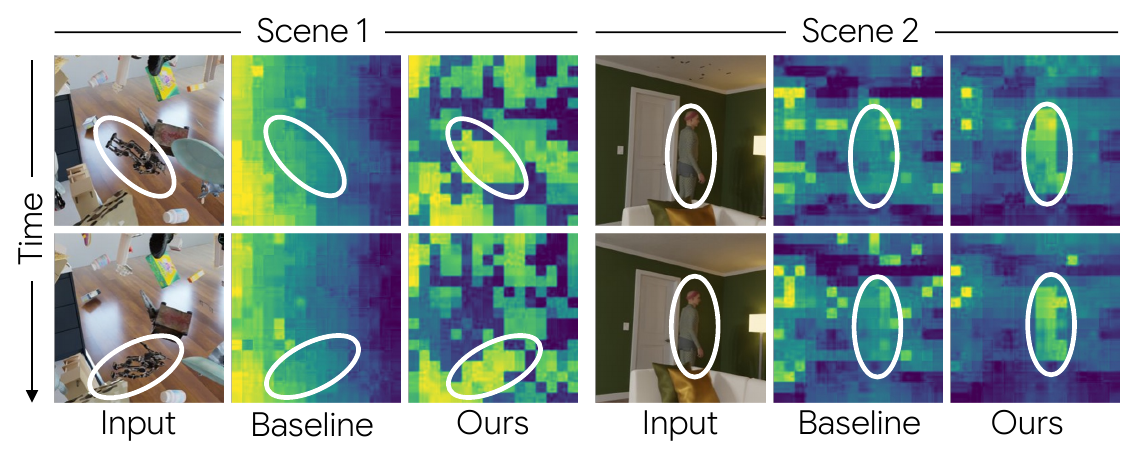}

\caption{\textbf{Feature improvement of \arrow{}.} We visualize the first principal component of the encoder tokens from the intermediate block for the frozen baseline and for Ours. Salient objects (white ellipses) blend into their surroundings in the baseline but are sharply delineated by \arrow{}.}
\label{fig:feat_improve}

\end{wrapfigure}
\paragraph{Refined representation.} \cref{fig:feat_improve} visualizes the first principal component of the encoder tokens of D4RT and \arrow{} over time.
In the base model, salient objects blend into their surroundings, while \arrow{} delineates them sharply and consistently across frames.
Since the decoder is frozen, this change in the representation is what allows it to produce sharper and more accurate geometry.

\paragraph{Efficiency.}
\cref{tab:efficiency} reports the cost of reconstructing every pixel of a 48-frame DAVIS clip at its native resolution. \arrow{} increases the encoder latency of D4RT. However, this is still far more efficient than feeding the same $512\times512$ frames to the encoder of D4RT. Doing so quadruples its token count and forces the decoder to attend to four times as many tokens, ultimately making reconstruction $3.3\times$ slower. Compared with D4RT, the inference time of \arrow{} is nearly unchanged, with compute and end-to-end time increasing by at most 0.4\%. Additional analysis is provided in the supplementary material.

%% file: tables/origres_video_depth.tex
\begin{table}[t]
\centering
\footnotesize
\caption{\textbf{Video depth and point map estimation.} Quantitative results for both video depth and point map estimation across benchmarks. S and SS denote scale alignment and scale-and-shift alignment, respectively.}
\label{tab:depth}

\tabcolsep=0.65em
\adjustbox{max width=\linewidth}{
\begin{tabular}{@{}l cccc cc cc cc cc cc cc cc cc}
\toprule
 \multirow{3}[3]{*}{\textbf{Method}} & \multicolumn{4}{c}{\textbf{Point Cloud}} & \multicolumn{16}{c}{\textbf{Video Depth} (AbsRel~$\downarrow$)} \\
\cmidrule(lr){2-5}\cmidrule(lr){6-21}
 & {\textbf{Sintel}} & {\textbf{ScanNet}} & {\textbf{Dycheck}} & {\textbf{7-Scenes}} & \multicolumn{2}{c}{\textbf{Sintel}} & \multicolumn{2}{c}{\textbf{ScanNet}}  & \multicolumn{2}{c}{\textbf{TUM-Dynamics}} & \multicolumn{2}{c}{\textbf{Bonn}} & \multicolumn{2}{c}{\textbf{Dycheck}} & \multicolumn{2}{c}{\textbf{ETH3D}} & \multicolumn{2}{c}{\textbf{7-Scenes}} & \multicolumn{2}{c}{\textbf{Average}} \\
\cmidrule(lr){2-2}\cmidrule(lr){3-3}\cmidrule(lr){4-4}\cmidrule(lr){5-5}\cmidrule(lr){6-7}\cmidrule(lr){8-9}\cmidrule(lr){10-11}\cmidrule(lr){12-13}\cmidrule(lr){14-15}\cmidrule(lr){16-17}\cmidrule(lr){18-19}\cmidrule(lr){20-21}
 & L1~$\downarrow$ & L1~$\downarrow$ & L1~$\downarrow$ & L1~$\downarrow$ & S & SS & S & SS &  S & SS   & S & SS & S & SS & S & SS & S & SS & S & SS \\
\midrule
SpatialTrackerV2~\cite{xiao2025spatialtrackerv2} & 1.146 & 0.0560 & 0.05794 & 0.0647 & 0.287 & 0.190 & 0.0623 & 0.0510 & 0.1133 & 0.0938 & 0.060 & 0.058 & 0.1265 & 0.0825 & 0.0914 & 0.0865 & 0.0753 & 0.0672 & 0.1165 & 0.0899 \\
VGGT~\cite{wang2025vggt} & 1.632 & 0.0834 & 0.08092 & 0.0788 & 0.352 & 0.272 & 0.0871 & 0.0726 & 0.1720 & 0.1404 & 0.078 & 0.101 & 0.1569 & 0.1193 & 0.1077 & 0.1016 & 0.0898 & 0.0777 & 0.1491 & 0.1264 \\
DepthAnything3~\cite{lin2025depth} & 1.370 & 0.0478 & 0.04497 & \best0.0562 & 0.334 & 0.222 & 0.0451 & 0.0413 & 0.1386 & 0.1064 & 0.050 & 0.046 & 0.1073 & 0.0734 & 0.0757 & 0.0659 & 0.0636 & 0.0602 & 0.1163 & 0.0879 \\
MegaSaM~\cite{li2025megasam} & 1.486 & 0.0427 & 0.04131 & 0.0587 & 0.441 & 0.258 & 0.0423 & 0.0405 & 0.0967 & \thirdbest0.0797 & 0.070 & 0.053 & 0.0992 & 0.0677 & 0.2086 & 0.1869 & 0.0674 & 0.0638 & 0.1465 & 0.1071 \\
MapAnything~\cite{keetha2026mapanything} & 1.377 & 0.0473 & 0.04899 & 0.0592 & 0.428 & 0.282 & 0.0477 & 0.0420 & 0.1219 & 0.1127 & 0.063 & 0.062 & 0.1081 & 0.0773 & 0.0847 & 0.0795 & 0.0680 & 0.0650 & 0.1316 & 0.1029 \\
$\pi^3$~\cite{wang2026pi} & 1.059 & 0.0322 & 0.04133 & \best0.0562 & 0.282 & 0.193 & 0.0314 & 0.0274 & \secondbest0.0857 & \secondbest0.0742 & 0.054 & 0.040 & 0.0830 & 0.0705 & \best0.0338 & \best0.0324 & 0.0643 & 0.0595 & 0.0906 & 0.0710 \\
VGGT-$\Omega$~\cite{wang2026vggtomega} & \secondbest0.828 & 0.0472 & \thirdbest0.03673 & \thirdbest0.0586 & 0.223 & \thirdbest0.156 & 0.0457 & 0.0431 & \best0.0699 & \best0.0593 & 0.053 & 0.047 & 0.0770 & 0.0577 & \secondbest0.0516 & \secondbest0.0485 & 0.0666 & 0.0588 & 0.0838 & 0.0672 \\
\name~\cite{zhang2026efficiently} & 0.844 & \thirdbest0.0285 & 0.03764 & 0.0747 & \thirdbest0.189 & \secondbest0.152 & \thirdbest0.0210 & \thirdbest0.0190 & 0.0957 & 0.0855 & \thirdbest0.036 & \thirdbest0.036 & \thirdbest0.0594 & \thirdbest0.0478 & 0.0539 & 0.0519 & \secondbest0.0585 & \secondbest0.0549 & \thirdbest0.0734 & \secondbest0.0639 \\
\midrule
\textbf{\arrow{}-S} & \thirdbest0.840 & \secondbest0.0282 & \secondbest0.03455 & 0.0747 & \secondbest0.182 & \thirdbest0.156 & \secondbest0.0202 & \secondbest0.0184 & \thirdbest0.0944 & 0.0849 & \best0.034 & \best0.034 & \secondbest0.0569 & \secondbest0.0472 & 0.0546 & 0.0525 & \best0.0584 & \best0.0547 & \secondbest0.0715 & \thirdbest0.0640 \\
\textbf{\arrow{}-L} & \best0.780 & \best0.0280 & \best0.03415 & 0.0742 & \best0.170 & \best0.147 & \best0.0201 & \best0.0182 & 0.0965 & 0.0872 & \secondbest0.035 & \best0.034 & \best0.0553 & \best0.0469 & \thirdbest0.0522 & \thirdbest0.0495 & \thirdbest0.0589 & \secondbest0.0549 & \best0.0697 & \best0.0625 \\
\bottomrule
\end{tabular}
}

\end{table}

%% file: tables/arrow_extension.tex
\begin{wraptable}{r}{.485\textwidth}
\centering

\footnotesize
\caption{\textbf{Application to VGGT and VGGT-$\Omega$.}}
\label{tab:arrow_application}

\setlength{\tabcolsep}{3pt}
\adjustbox{max width=\linewidth}{
    \begin{tabular}{@{}lcccc}
    \toprule
     & & Point Cloud & \multicolumn{2}{c}{Video Depth} \\
    \cmidrule(lr){3-3} \cmidrule(lr){4-5}
    Method & \begin{tabular}[c]{@{}c@{}}\# trainable\\params\end{tabular} & Avg.\ L1$\downarrow$ & Avg.\ S$\downarrow$ & Avg.\ SS$\downarrow$ \\
    \midrule
    \cone~VGGT~\cite{wang2025vggt} & -- & 0.4688 & 0.1491 & 0.1264 \\
    {\cone~+ Full FT} & {1.2B} & \secondbest{0.4466} & \best{{0.1049}} & \secondbest{0.0935} \\
    \cone~+ \arrow{} & 17.1M & \best{0.3289} & \secondbest0.1078 & \best{0.0920} \\
    \midrule
    \ctwo~VGGT-$\Omega$~\cite{wang2026vggtomega} & -- & \secondbest0.2426 & 0.0838 & \secondbest0.0672 \\
    {\ctwo~+ Full FT} & {1.1B} & {0.2637} & \secondbest{0.0816} & {0.0707} \\
    \ctwo~+ \arrow{} & 17.1M & \best{0.2360} & \best 0.0775 & \best{0.0631} \\
    \bottomrule
    \end{tabular}}

\end{wraptable}

%% file: tables/ablation_finetune.tex
\begin{table}[t]
\centering
\footnotesize
\caption{\textbf{Training strategy.}
We compare \arrow{} with fine-tuning (FT) D4RT, and with additionally fine-tuning the decoder on top of \arrow{}, on the same data. Video depth is evaluated with AbsRel under scale (S) and scale-and-shift (SS) alignment, and the average is taken over the video depth benchmarks shown.}
\label{tab:finetune}

\tabcolsep=0.55em
\adjustbox{max width=\linewidth}{
\begin{tabular}{@{}l c cc cc cc cc cc cc cc}
\toprule
\multirow{3}[3]{*}{\textbf{Method}} & \multirow{3}[3]{*}{\begin{tabular}{@{}c@{}}\textbf{\# trainable}\\ \textbf{params}\end{tabular}} & \multicolumn{2}{c}{\textbf{Point Cloud}} & \multicolumn{12}{c}{\textbf{Video Depth}} \\
\cmidrule(lr){3-4}\cmidrule(lr){5-16}
& & \textbf{\sintel} & \textbf{\scannet} & \multicolumn{2}{c}{\textbf{\sintel}} & \multicolumn{2}{c}{\textbf{\scannet}} & \multicolumn{2}{c}{\textbf{\tum}} & \multicolumn{2}{c}{\textbf{\bonn}} & \multicolumn{2}{c}{\textbf{\dycheck}} & \multicolumn{2}{c}{\textbf{Average}} \\
\cmidrule(lr){3-3}\cmidrule(lr){4-4}\cmidrule(lr){5-6}\cmidrule(lr){7-8}\cmidrule(lr){9-10}\cmidrule(lr){11-12}\cmidrule(lr){13-14}\cmidrule(lr){15-16}
& & L1~$\downarrow$ & L1~$\downarrow$ & S~$\downarrow$ & SS~$\downarrow$ & S~$\downarrow$ & SS~$\downarrow$ & S~$\downarrow$ & SS~$\downarrow$ & S~$\downarrow$ & SS~$\downarrow$ & S~$\downarrow$ & SS~$\downarrow$ & S~$\downarrow$ & SS~$\downarrow$ \\
\midrule
\cone~\name~\cite{zhang2026efficiently} & -- & 0.844 & 0.0285 & 0.189 & 0.152 & 0.0210 & 0.0190 & \secondbest0.0957 & \secondbest0.0855 & 0.036 & 0.036 & 0.0594 & 0.0478 & 0.0802 & 0.0681 \\
\cone~+ Decoder FT & 143.5M & 0.835 & 0.0283 & 0.200 & 0.154 & 0.0204 & \secondbest0.0184 & 0.1088 & 0.0932 & 0.0368 & 0.0361 & 0.0601 & 0.0525 & 0.0852 & 0.0708 \\
\cone~+ Encoder FT & 1.0B & 0.843 & 0.0282 & \secondbest0.179 & \secondbest0.151 & 0.0209 & 0.0188 & 0.0983 & 0.0861 & 0.0369 & 0.0360 & \best0.0546 & 0.0480 & 0.0779 & 0.0680 \\
\cone~+ Full FT & 1.2B & 0.833 & 0.0286 & 0.182 & \secondbest0.151 & 0.0214 & 0.0189 & 0.1004 & 0.0869 & 0.0382 & 0.0366 & \secondbest0.0552 & 0.0490 & 0.0794 & 0.0685 \\
\midrule
\ctwo~\arrow{}-S & 20.8M & 0.840 & 0.0282 & 0.182 & 0.156 & 0.0202 & \secondbest0.0184 & \best0.0944 & \best0.0849 & \best0.034 & \best0.034 & 0.0569 & \secondbest0.0472 & \secondbest0.0775 & 0.0681 \\
\ctwo~+ Decoder FT & 164.3M & \secondbest0.815 & \best0.0278 & 0.188 & \best0.147 & \best0.0200 & \best0.0182 & 0.0974 & 0.0869 & 0.0361 & \secondbest0.0354 & 0.0565 & 0.0493 & 0.0796 & \secondbest0.0674 \\
\cthree~\arrow{}-L & 57.6M & \best0.780 & \secondbest0.0280 & \best0.170 & \best0.147 & \secondbest0.0201 & \best0.0182 & 0.0965 & 0.0872 & \secondbest0.035 & \best0.034 & 0.0553 & \best0.0469 & \best0.0754 & \best0.0667 \\
\bottomrule
\end{tabular}}

\end{table}

%% file: tables/ablation_integ.tex
\begin{table}[t]
\centering
\footnotesize
\caption{\textbf{Ablation study.} Video depth AbsRel, PSNR, SSIM, and Edge PSNR (PSNR on Sobel depth gradients) averaged over the six real-world benchmarks (ScanNet, TUM-Dynamics, Bonn, Dycheck, ETH3D, 7-Scenes).}
\label{tab:abl_inj}
\label{tab:abl_res}

\setlength{\tabcolsep}{3.4pt}
\adjustbox{max width=1.0\linewidth}{
    \begin{tabular}{lccc ccccc}
    \toprule
    \multirow{2}{*}{\textbf{Injection}} & \multirow{2}{*}{\textbf{Blocks}} & \multirow{2}{*}{\textbf{Gate}} & \multirow{2}{*}{\textbf{Res. ($H'\times W'$)}} & \multicolumn{5}{c}{\textbf{Video Depth (Avg.)}} \\
    \cmidrule(lr){5-9}
     &  &  &  & AbsRel (S)$\downarrow$ & AbsRel (SS)$\downarrow$ & PSNR$\uparrow$ & SSIM$\uparrow$ & Edge PSNR$\uparrow$ \\
    \midrule
    None (D4RT~\cite{zhang2026efficiently}) & -- & -- & -- & 0.0540 & 0.0491 & 36.81 & 0.8826 & 27.44 \\
    \midrule
    Early & $\{3, 7, 11\}$ & \cmark & $512\times512$ & 0.0540 & 0.0492 & 36.83 & 0.8829 & 27.48 \\
    Intermediate & $\{15, 19, 23\}$ & \cmark & $512\times512$ & \best 0.0531 & \best 0.0486 & \best 36.93 & \best 0.8836 & \best 27.53 \\
    Late & $\{27, 31, 35\}$ & \cmark & $512\times512$ & 0.0539 & 0.0494 & 36.80 & 0.8827 & 27.40 \\
    \midrule
    Intermediate & $\{15, 19, 23\}$ & \xmark & $512\times512$ & 0.0538 & 0.0493 & 36.76 & 0.8825 & 27.35 \\
    \midrule
    Intermediate & $\{15, 19, 23\}$ & \cmark & $256\times256$ & 0.0537 & 0.0489 & \secondbest 36.90 & \secondbest 0.8834 & 27.51 \\
    Intermediate & $\{15, 19, 23\}$ & \cmark & $720\times720$ & \secondbest 0.0532 & \secondbest 0.0487 & \best 36.93 & \secondbest 0.8834 & \secondbest 27.52 \\
    \bottomrule
    \end{tabular}
}

\end{table}

%% file: tables/efficiency_inference.tex
\begin{table}[t]
  \centering
  \footnotesize
  \caption{\textbf{Inference cost.} Reconstruction of every pixel of a 48-frame DAVIS clip at its native resolution ($854\times480$, i.e.\ 19.7M decoded queries).}
  \label{tab:efficiency}

  \adjustbox{max width=\linewidth}{
      \begin{tabular}{@{}lrrrrr@{}}
        \toprule
        Method & Params & Enc.\ (ms) & PFLOPs & Time (s) & Mem.\ (GB) \\
        \midrule
        D4RT~\cite{zhang2026efficiently} & 1.2B & 82 & 10.33 & 80.1 & 10.3 \\
        \quad at $512^2$ & 1.2B & 785\,{\scriptsize(9.6$\times$)} & 28.18\,{\scriptsize(2.7$\times$)} & 265.4\,{\scriptsize(3.3$\times$)} & 10.6\,{\scriptsize(+0.3)} \\
        \midrule
        \arrow{}-S & 1.48B & 339\,{\scriptsize(4.2$\times$)} & 10.37\,{\scriptsize(+0.3\%)} & 80.3\,{\scriptsize(+0.4\%)} & 11.3\,{\scriptsize(+1.0)} \\
        \arrow{}-L & 1.52B & 346\,{\scriptsize(4.2$\times$)} & 10.37\,{\scriptsize(+0.4\%)} & 80.2\,{\scriptsize(+0.2\%)} & 11.4\,{\scriptsize(+1.1)} \\
        \bottomrule
      \end{tabular}}

\end{table}

%% file: sec/6_conclusion.tex
\section{Conclusion}
\label{sec:conclusion}

We presented \arrow{}, a simple yet effective lightweight adapter that enables frozen feed-forward 3D and 4D reconstruction models to recover fine geometry at high resolution. Our analysis showed that reconstruction fidelity is fundamentally bottlenecked by the encoder representation rather than the decoder, as even arbitrary-resolution query decoders gain little from high-resolution decoding. \arrow{} directly addresses this bottleneck with minimal architectural complexity: rather than relying on expensive video backbones, it injects high-resolution features from an off-the-shelf 2D image foundation model into intermediate encoder blocks via zero-initialized gated cross-attention. Across both coordinate-based and dense architectures, \arrow{} improves high-resolution depth and point map accuracy and faithfully recovers thin structures without quadratically scaling token counts.

%% file: sec/appendix.tex
\clearpage
\appendix
\setcounter{table}{0}
\renewcommand{\thetable}{S\arabic{table}}
\setcounter{figure}{0}
\renewcommand{\thefigure}{S\arabic{figure}}
\renewcommand{\theHfigure}{appendix.\arabic{figure}}
\renewcommand{\theHtable}{appendix.\arabic{table}}

\section*{Appendix}
\addcontentsline{toc}{section}{Appendix}

\subsection*{Overview}
The \href{https://crossbow-paper.github.io/}{project page} includes an interactive viewer with synchronized comparisons of \arrow{} and baseline methods. Readers can inspect 3D reconstructions, compare video depth estimates over time, and explore 3D point tracks from different viewpoints.

This supplementary material is organized as follows.
\begin{itemize}
    \item[\textbf{\ref{sec:supp_code}}] \textbf{Pseudo Code.} PyTorch-like pseudo code of \arrow{} (\cref{alg:arrow}) and its hyper-parameters.
    \item[\textbf{\ref{sec:supp_extractor}}] \textbf{Choice of the 2D Feature Extractor.} \arrow{} with a different frozen 2D foundation model, I-JEPA, in place of DINOv3 (\cref{tab:supp_extractor}, \cref{fig:supp_ijepa}).
    \item[\textbf{\ref{sec:supp_efficiency}}] \textbf{Efficiency Analysis.} Benchmark setup, a breakdown of the inference cost (\cref{fig:supp_breakdown}), and its scaling with the input resolution (\cref{tab:supp_scaling}, \cref{fig:supp_scaling}).
    \item[\textbf{\ref{sec:supp_results}}] \textbf{Additional Results.} Surface normals (\cref{fig:supp_normal}), point map and video depth estimation (\cref{fig:supp_pointmap,fig:supp_depth,fig:supp_moving}), camera pose estimation (\cref{tab:supp_camera,tab:supp_add_camera}), optical flow (\cref{tab:supp_flow}), 2D and 3D point tracking (\cref{tab:supp_flow,tab:supp_tracking}, \cref{fig:supp_tracking,fig:supp_tracking_qual}), and depth fidelity evaluation (\cref{tab:supp_sintel_metrics}).
    \item[\textbf{\ref{sec:supp_limitations}}] \textbf{Limitations and Future work.} Discussion of limitations and future directions.
\end{itemize}

\section{Pseudo Code}
\label{sec:supp_code}

\cref{alg:arrow} summarizes \arrow{} in a PyTorch-like style.
Since it only calls the tokenizer, the encoder blocks, the readout, and the decoder of the frozen base model, it applies to any feed-forward reconstruction model with a transformer encoder.
Each base model only sets a few hyper-parameters, most notably the number $\tau$ of frames covered by the tokens of one frame group, with $\tau=2$ for the $2\times16\times16$ spatio-temporal patches of D4RT and $\tau=1$ for models with per-frame tokens such as VGGT and VGGT-$\Omega$. We use DINOv3 ViT-L/16 with $\mathcal{K}=\{7,15,23\}$ at $H'\times W'=512\times512$, an input and supervision resolution of $h\times w=256\times256$, $d=768$, 16 attention heads, and $\mathcal{L}=\{15,19,23\}$ for \arrow{}-S or $\{3,7,\dots,35\}$ for \arrow{}-L.

\input{supp_figures/pseudo_code}

\section{Choice of the 2D Feature Extractor}
\label{sec:supp_extractor}
\begin{figure}[t]
  \centering
  \includegraphics[width=\linewidth]{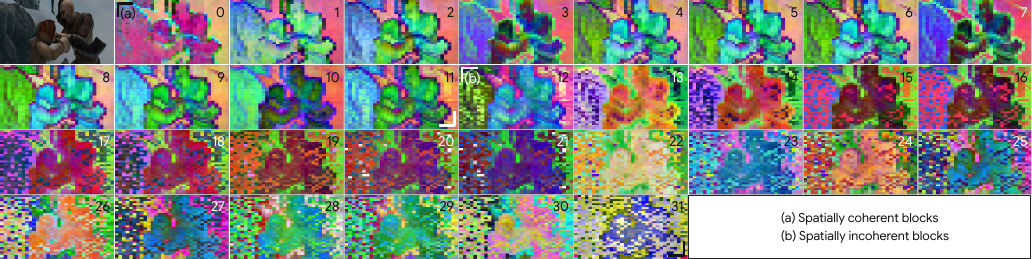}
  \caption{\textbf{PCA visualizations of I-JEPA.}}
  \label{fig:supp_ijepa}
\end{figure}

\arrow{} extracts the high-resolution features with a frozen DINOv3 ViT-L/16~\cite{simeoni2025dinov3}. To test whether \arrow{} depends on this particular model, we replace it with I-JEPA~\cite{assran2023self}, which is pre-trained on different data and with a different self-supervised objective, namely predicting the representations of masked image regions. We use the official I-JEPA ViT-H/16 checkpoint\footnote{https://github.com/facebookresearch/ijepa}, pre-trained on ImageNet-1k. All other settings are unchanged: the frames are resized to $512 \times 512$, which gives the same $32 \times 32$ token grid, and the injection blocks, training data, objective, and schedule stay the same. The wider I-JEPA tokens only enlarge the projection $\mathrm{W}_p$, so \arrow-S and \arrow-L have 21.4M and 58.2M trainable parameters instead of 20.8M and 57.6M. Since the features of I-JEPA ViT-H become spatially incoherent beyond its twelfth block in PCA visualizations (\cref{fig:supp_ijepa}), we take the patch tokens of blocks $\{3, 7, 11\}$, spread over its first twelve blocks as $\{7, 15, 23\}$ are over DINOv3.
As shown in Tab.~\ref{tab:supp_extractor}, \arrow{} is not tied to DINOv3: with I-JEPA features, both variants still improve the average error of D4RT on the six real-world benchmarks. DINOv3 nevertheless performs best with both
variants, even though it is half the size of I-JEPA ViT-H, which suggests that the quality of the pre-trained features matters more than the size of the extractor. The two extractors are close on the real-world benchmarks and differ most on Sintel, the only synthetic benchmark. We attribute this to the much narrower pre-training of I-JEPA, on the 1.3M images of ImageNet-1k: its features are likely less robust outside the natural-image domain. Overall, \arrow{} works with different frozen 2D foundation models and benefits from stronger ones, so future 2D models can be plugged in by retraining only the lightweight adapter, while the reconstruction model stays frozen.

\begin{table}[t]
\centering
\footnotesize
\caption{\textbf{Choice of the 2D feature extractor.} We replace the frozen DINOv3 ViT-L/16~\cite{simeoni2025dinov3} of \arrow{} (default) with the official I-JEPA ViT-H/16~\cite{assran2023self} and keep all other settings fixed. Real-world: video depth AbsRel averaged over the six real-world benchmarks (ScanNet, TUM-Dynamics, Bonn, Dycheck, ETH3D, 7-Scenes).}
\label{tab:supp_extractor}

\setlength{\tabcolsep}{3pt}
\adjustbox{max width=1.0\linewidth}{
    \begin{tabular}{llcc cc ccc}
    \toprule
    \multirow{2}{*}{\textbf{Variant}} & \multirow{2}{*}{\textbf{2D extractor}} & \multirow{2}{*}{\textbf{Size}} & \multirow{2}{*}{\textbf{Data}} & \multicolumn{2}{c}{\textbf{Real-world (Avg.)}} & \multicolumn{3}{c}{\textbf{Sintel}} \\
    \cmidrule(lr){5-6} \cmidrule(l){7-9}
     & & & & S$\downarrow$ & SS$\downarrow$ & PC$\downarrow$ & S$\downarrow$ & SS$\downarrow$ \\
    \midrule
    D4RT~\cite{zhang2026efficiently} & -- & -- & -- & 0.0540 & 0.0491 & 0.844 & 0.189 & 0.152 \\
    \midrule
    \multirow{2}{*}{\arrow-S} & DINOv3 ViT-L/16 & 0.3B & LVD-1.7B & \best{0.0531} & \best{0.0486} & \best{0.840} & \best{0.182} & 0.156 \\
     & I-JEPA ViT-H/16 & 0.6B & IN-1k & 0.0535 & 0.0487 & 0.844 & 0.187 & \best{0.154} \\
    \midrule
    \multirow{2}{*}{\arrow-L} & DINOv3 ViT-L/16 & 0.3B & LVD-1.7B & \best{0.0530} & \best{0.0486} & \best{0.780} & \best{0.170} & \best{0.147} \\
     & I-JEPA ViT-H/16 & 0.6B & IN-1k & 0.0531 & 0.0487 & 0.931 & 0.240 & 0.177 \\
    \bottomrule
    \end{tabular}
    }
\end{table}

\begin{figure}[t]
  \centering
  \includegraphics[width=\linewidth]{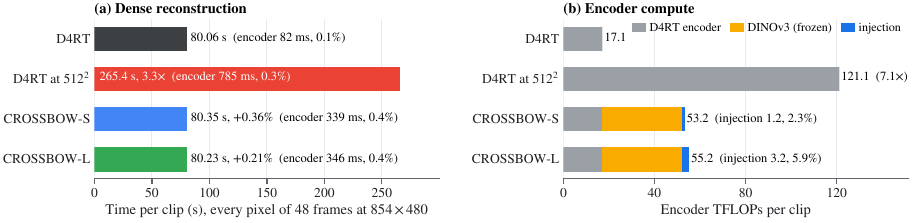}
  \caption{\textbf{Cost breakdown of dense reconstruction} of a 48-frame
  DAVIS clip at $854\times480$ on one TPU chip. ``D4RT at $512^2$''
  feeds the $512\times512$ frames used by \arrow{} to the D4RT
  encoder itself. (a)~End-to-end time, relative to
  D4RT; in brackets: latency and share of the encoder. (b)~Encoder FLOPs,
  split into the D4RT encoder, the frozen DINOv3 at $512\times512$ and the
  injection layers.}
  \label{fig:supp_breakdown}
\end{figure}

\section{Efficiency Analysis}
\label{sec:supp_efficiency}

\paragraph{Setup.}
We benchmark all models on a single TPU v4 chip with the inputs of our DAVIS evaluation, \ie, 48-frame clips decoded at their native resolution of $854\times480$, which amounts to 19.7M queries per clip processed in batches of 16,384.
The encoder of D4RT runs at $256\times256$ and DINOv3 at $512\times512$.
We report latencies per clip, taking the median of three timed runs (ten for programs shorter than a second) after compilation and a warm-up run, and then the median over five clips, which have the same size and all lie within 0.2\% of this median.
Latencies exclude compilation, video decoding, and host transfers.
The resolution scaling experiment uses a single clip.
Fig.~\ref{fig:supp_breakdown} breaks down the costs of Tab.~\ref{tab:efficiency} in the main paper.

\begin{wrapfigure}[13]{r}{.56\textwidth}
  \centering
  \vspace{-10pt}

  \includegraphics[width=\linewidth]{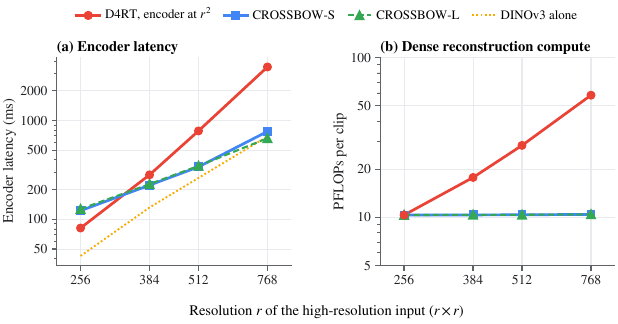}

  \caption{\textbf{Computational cost across input resolutions.} (a)~Encoder latency and (b)~FLOPs of dense reconstruction per
  48-frame clip on one TPU chip.}
  \label{fig:supp_scaling}
\end{wrapfigure}
\noindent\textbf{Resolution scaling.}\enspace
\cref{tab:supp_scaling} and \cref{fig:supp_scaling} extend this comparison to other input resolutions.
Running the encoder of D4RT at $r\times r$ multiplies its tokens by $(r/256)^2$, so from $r=256$ to $768$ its encoder FLOPs grow $28\times$, its encoder latency $43\times$, and the FLOPs of dense reconstruction $5.6\times$, since the decoder cross-attends to all tokens.
The cost of \arrow{} instead grows only through DINOv3, which processes every frame independently, while dense reconstruction stays same as D4RT at every resolution.

\input{supp_figures/tab_scaling}

\FloatBarrier

\begin{figure}[t]
  \centering

  \includegraphics[width=\linewidth]{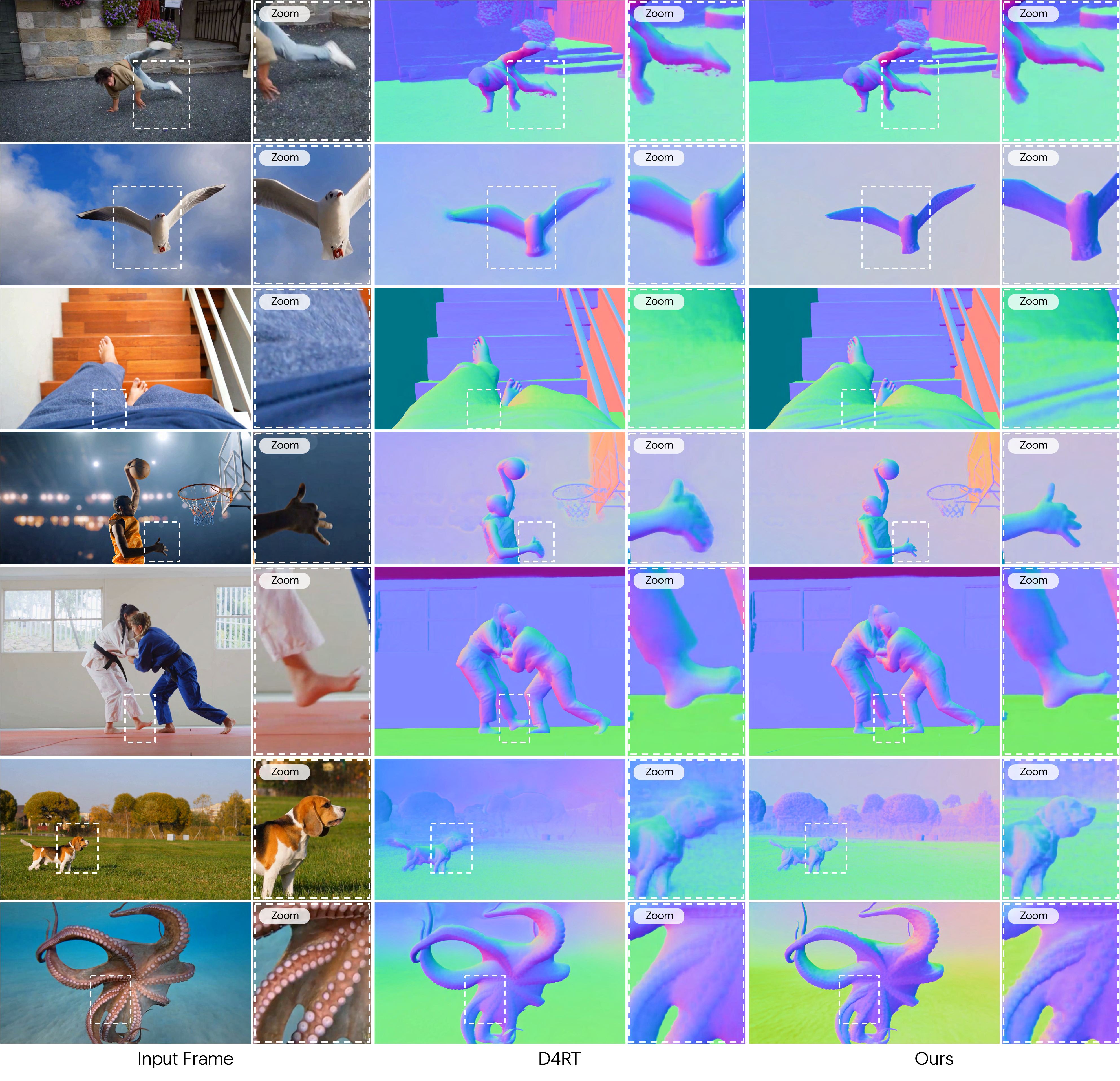}

    \caption{\textbf{Surface normals on in-the-wild videos.}
    Normals predicted by the frozen normal head of D4RT and Ours, with zoomed-in regions next to each result. Ours recovers fingers, toes, wings, and suckers that D4RT blurs.}
  \label{fig:supp_normal}
\end{figure}

\section{Additional Results}
\label{sec:supp_results}

\paragraph{Surface normals.}
\cref{fig:supp_normal} compares the surface normals predicted by the normal head of D4RT and of \arrow{} on in-the-wild scenes. Since the normal head is part of the frozen decoder, these differences again come entirely from the refined representation. As normals capture the local orientation of surfaces, they reveal fine detail that is hard to see in depth maps. D4RT merges fingers, toes, and the tips of wings and tentacles into smooth blobs, while \arrow{} separates individual fingers and toes, sharpens the outlines of the wings and tentacles, and recovers background structures such as the tree line behind the dog.

\begin{figure}[t]
  \centering

  \includegraphics[width=\linewidth]{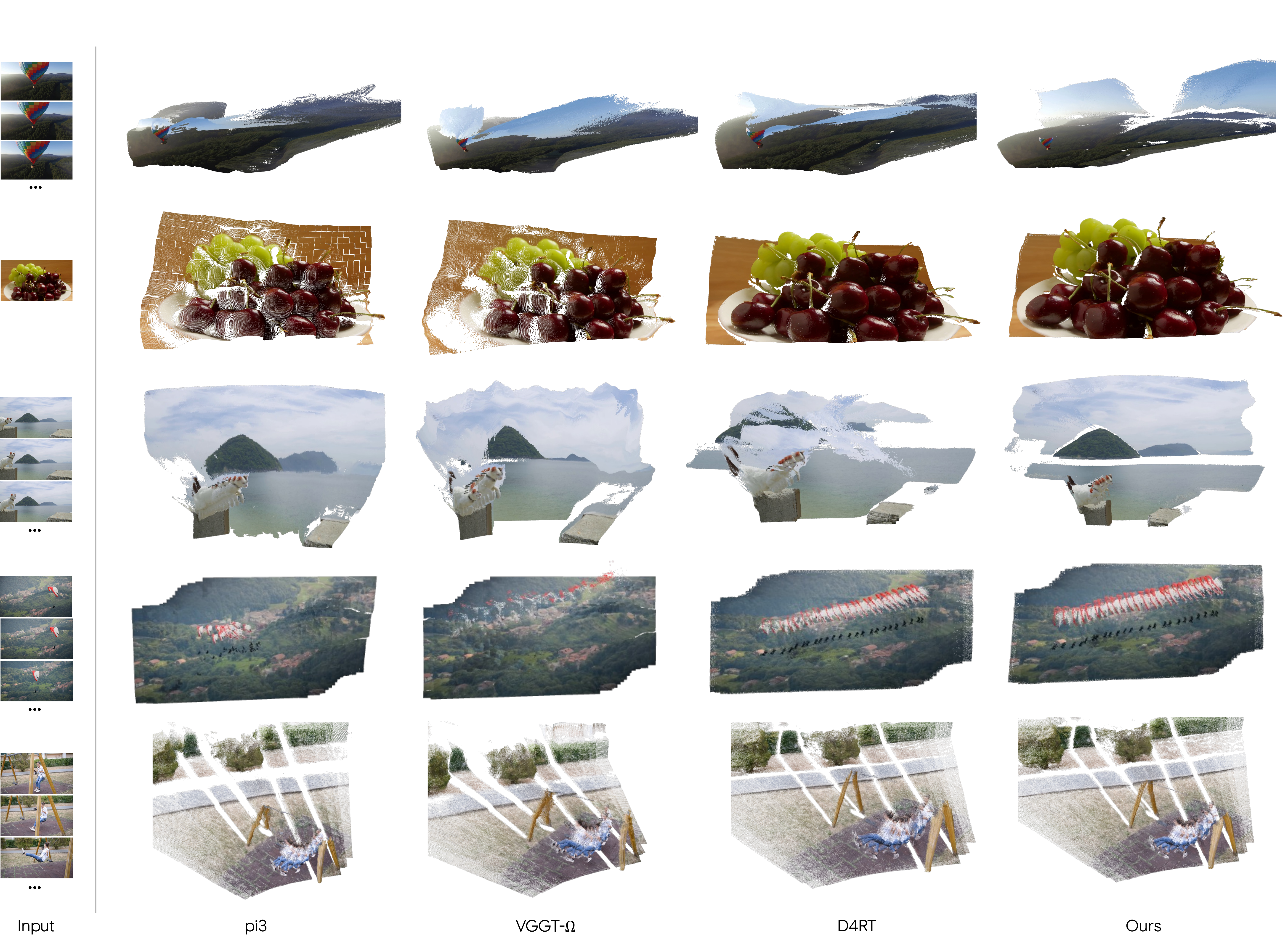}

  \caption{\textbf{Additional pointmap results.}}
  \label{fig:supp_pointmap}
\end{figure}

\begin{figure}[t]
  \centering

  \includegraphics[width=\linewidth]{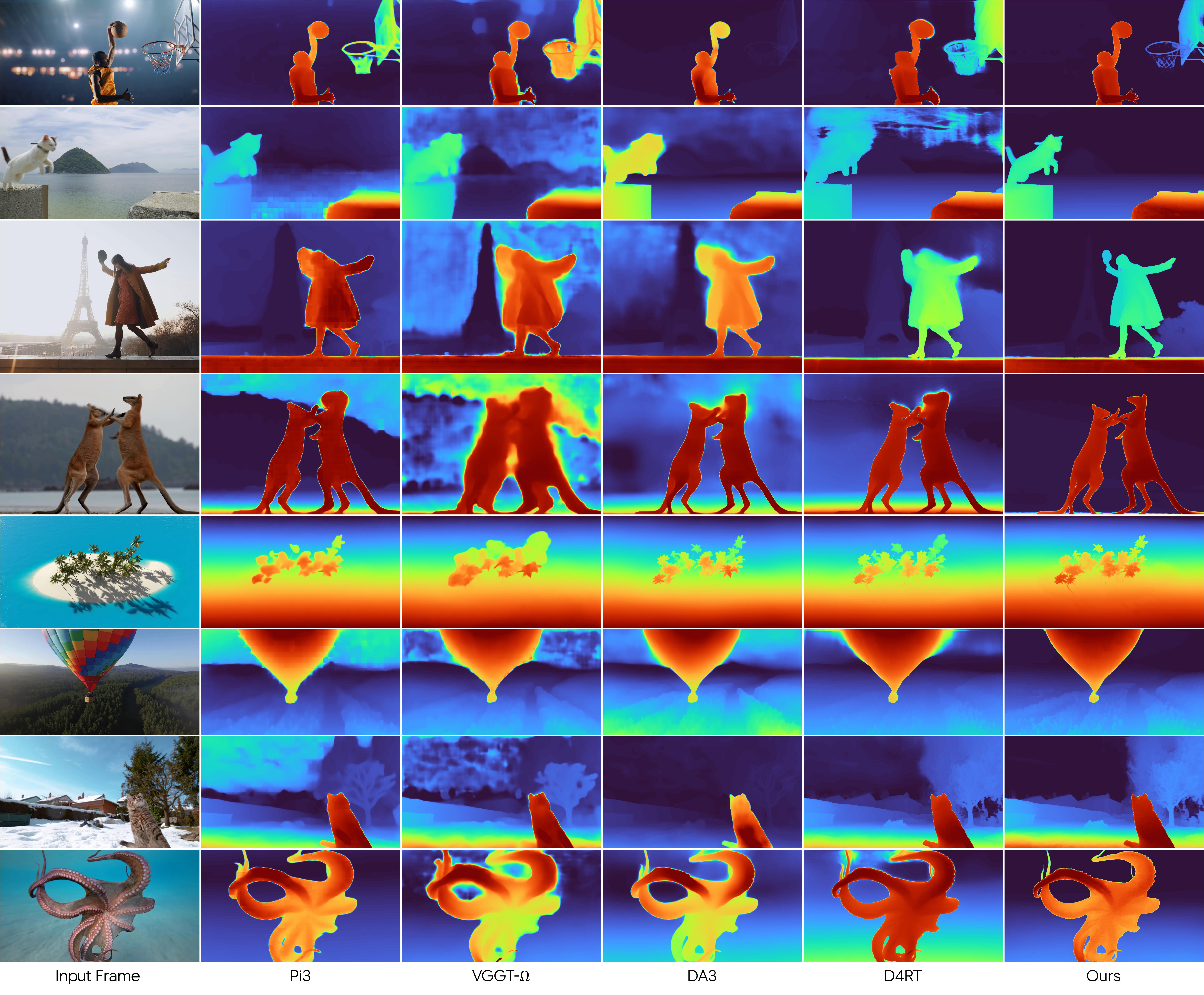}

  \caption{\textbf{Additional video depth results.}}
  \label{fig:supp_depth}
\end{figure}

\paragraph{Pointmap and video depth.}
\cref{fig:supp_pointmap,fig:supp_depth} provide additional qualitative comparisons for point map and video depth estimation across diverse scenes. In point map reconstruction (\cref{fig:supp_pointmap}), competing feed-forward reconstruction methods ($\pi^3$, VGGT-$\Omega$, and D4RT) often suffer from bleeding points along depth discontinuities and fail to capture fine geometry; for instance, D4RT also struggles to maintain a consistent scale for the woman on the swing across frames. In contrast, \arrow{} recovers thin structures such as the cherry stems and the poles of the swing set with temporally consistent geometry, while cleanly separating foreground objects from the sky. Similarly, in video depth estimation (\cref{fig:supp_depth}), baseline models frequently blur intricate structures or blend foreground regions into similarly colored backgrounds and overcast skies. Although Pi3 and DA3 occasionally preserve sharp boundaries, they suffer from blocky patch artifacts and non-smooth depth surfaces. By contrast, \arrow{} produces smooth, coherent depth while sharply resolving fine details, including the basketball net, the four blades of the windmill, the palm fronds, and the silhouettes of the kangaroos and the cat. Finally, \cref{fig:supp_moving} highlights a challenging 24-frame sequence of a small, fast-moving duck taking off. While VGGT-$\Omega$ smears the bird into a streak across frames and D4RT loses its wings and degrades in later frames, \arrow{} preserves the complete silhouette, including the raised wing, throughout the motion. Additional interactive qualitative results are provided in the \href{https://crossbow-paper.github.io/}{project page}.

\begin{table}[t]
\centering
\footnotesize
\caption{\textbf{Camera pose estimation.}}
\label{tab:supp_camera}

\setlength{\tabcolsep}{3pt}
\adjustbox{max width=\ifdim\width>\columnwidth\columnwidth\else\width\fi}{%
\begin{tabular}{lcccccc}
\toprule
\multirow{2}{*}{Method} & \multicolumn{3}{c}{Sintel (final)} & \multicolumn{3}{c}{ScanNet} \\
\cmidrule(lr){2-4}\cmidrule(lr){5-7}
 & ATE$\downarrow$ & RPE-T$\downarrow$ & RPE-R$\downarrow$ & ATE$\downarrow$ & RPE-T$\downarrow$ & RPE-R$\downarrow$ \\
\midrule
MegaSaM & \thirdbest0.074 & \thirdbest0.030 & \best0.126 & 0.029 & 0.016 & 0.839 \\
VGGT & 0.168 & 0.056 & 0.428 & 0.016 & \secondbest0.012 & 0.316 \\
MapAnything & 0.202 & 0.089 & 2.383 & 0.023 & 0.016 & 0.438 \\
SpatialTrackerV2 & 0.126 & 0.053 & 1.052 & 0.018 & \secondbest0.012 & 0.324 \\
$\pi^3$ & 0.086 & 0.039 & 0.248 & \thirdbest0.015 & \best0.010 & \best0.291 \\
D4RT & \secondbest0.053 & \secondbest0.026 & \secondbest0.134 & \best0.014 & \best0.010 & \secondbest 0.305 \\
\midrule
\arrow{}-S & \best0.046 & \best0.024 & \thirdbest0.149 & \best0.014 & \best0.010 & 0.308 \\
\arrow{}-L & 0.082 & \secondbest0.026 & 0.167 & \best0.014 & \best0.010 & \thirdbest 0.306 \\
\bottomrule
\end{tabular}}

\end{table}

\begin{table}[t]
  \centering
  \caption{\textbf{Additional camera pose estimation on diverse benchmarks.} ATE, RPE-T and RPE-R (RPE-R in degrees) are computed after Sim(3) alignment of the predicted trajectory; AUC is the pose mean average accuracy at $30^\circ$ (\%). Sintel is the average of the clean and final passes. Kubric uses the held-out validation split with the standard and with randomized focal lengths (random $f$).}
  \label{tab:supp_add_camera}

  \setlength{\tabcolsep}{1.7pt}
  \adjustbox{max width=\textwidth}{%
  \begin{tabular}{l*{20}{c}}
  \toprule
  \multirow{2}{*}{Method} & \multicolumn{4}{c}{Sintel} & \multicolumn{4}{c}{ScanNet} & \multicolumn{4}{c}{TartanAir} & \multicolumn{4}{c}{Kubric} & \multicolumn{4}{c}{Kubric (random $f$)} \\
  \cmidrule(lr){2-5}\cmidrule(lr){6-9}\cmidrule(lr){10-13}\cmidrule(lr){14-17}\cmidrule(lr){18-21}
   & ATE$\downarrow$ & RPE-T$\downarrow$ & RPE-R$\downarrow$ & AUC$\uparrow$ & ATE$\downarrow$ & RPE-T$\downarrow$ & RPE-R$\downarrow$ & AUC$\uparrow$ & ATE$\downarrow$ & RPE-T$\downarrow$ & RPE-R$\downarrow$ & AUC$\uparrow$ & ATE$\downarrow$ & RPE-T$\downarrow$ & RPE-R$\downarrow$ & AUC$\uparrow$ & ATE$\downarrow$ & RPE-T$\downarrow$ & RPE-R$\downarrow$ & AUC$\uparrow$ \\
  \midrule
  D4RT & 0.0502 & \best0.0237 & \best0.133 & \best76.5 & 0.0141 & 0.00986 & \best0.305 & \best77.6 & 0.0179 & 0.0119 & 0.0840 & \best93.0 & \best0.00747 & \best0.00419 & 0.0331 & \best90.6 & 0.0238 & 0.00941 & 0.0776 & 81.6 \\
  \midrule
  \arrow{}-S & \best0.0474 & 0.0242 & 0.152 & 74.5 & \best0.0140 & 0.00986 & 0.308 & 77.4 & 0.0182 & 0.0124 & 0.0878 & 92.8 & 0.00755 & 0.00423 & \best0.0325 & 90.1 & \best0.0219 & \best0.00861 & 0.0730 & \best83.8 \\
  \arrow{}-L & 0.0686 & 0.0291 & 0.145 & 74.2 & \best0.0140 & \best0.00983 & 0.306 & \best77.6 & \best0.0176 & \best0.0116 & \best0.0827 & 92.8 & 0.00827 & 0.00474 & 0.0373 & 89.8 & 0.0227 & 0.00890 & \best0.0709 & 82.9 \\
  \bottomrule
  \end{tabular}}

\end{table}

\paragraph{Camera pose and optical flow.}
Since \arrow{} refines only the encoder of D4RT and keeps its decoder frozen, the refined model still answers every query that D4RT supports, and we evaluate these capabilities following the protocol of D4RT.
For camera pose (\cref{tab:supp_camera}), both variants match the accuracy of D4RT on ScanNet, and on the highly dynamic Sintel, \arrow{}-S reduces both the absolute and relative translation errors, achieving the lowest ATE among all methods. \cref{tab:supp_add_camera} reports camera pose estimation on further benchmarks. For optical flow on CVO (\cref{tab:supp_flow}), \arrow{}-S improves every metric, while \arrow{}-L performs on par with D4RT.

\FloatBarrier
\Needspace{8\baselineskip}
\begin{wraptable}[7]{r}{.47\textwidth}
\centering
\vspace{-10pt}

\footnotesize
\caption{\textbf{Depth fidelity and boundary sharpness on Sintel.}}
\label{tab:supp_sintel_metrics}

\setlength{\tabcolsep}{3.3pt}
\adjustbox{max width=\linewidth}{%
\begin{tabular}{lcccc}
\toprule
{Method} & {\# trainable} & {PSNR$\uparrow$} & {SSIM$\uparrow$} & {Edge PSNR$\uparrow$} \\
\midrule
D4RT~\cite{zhang2026efficiently} & -- & 27.92 & 0.8529 & 20.76 \\
\arrow{}-S & 20.8M & \secondbest 28.02 & \secondbest 0.8550 & \secondbest 20.82 \\
\arrow{}-L & 57.6M & \best 28.37 & \best 0.8578 & \best 20.87 \\
\bottomrule
\end{tabular}}

\end{wraptable}
\paragraph{Depth fidelity evaluation.}\enspace
\cref{tab:supp_sintel_metrics} additionally evaluates depth fidelity on Sintel (mean of Clean and Final passes) using depth PSNR, SSIM, and Edge PSNR. Both \arrow{} variants improve consistently over frozen D4RT across all three metrics, with \arrow{}-L achieving the highest fidelity and sharpest boundaries.

\begin{figure}[t]
  \centering

  \includegraphics[width=0.9\linewidth]{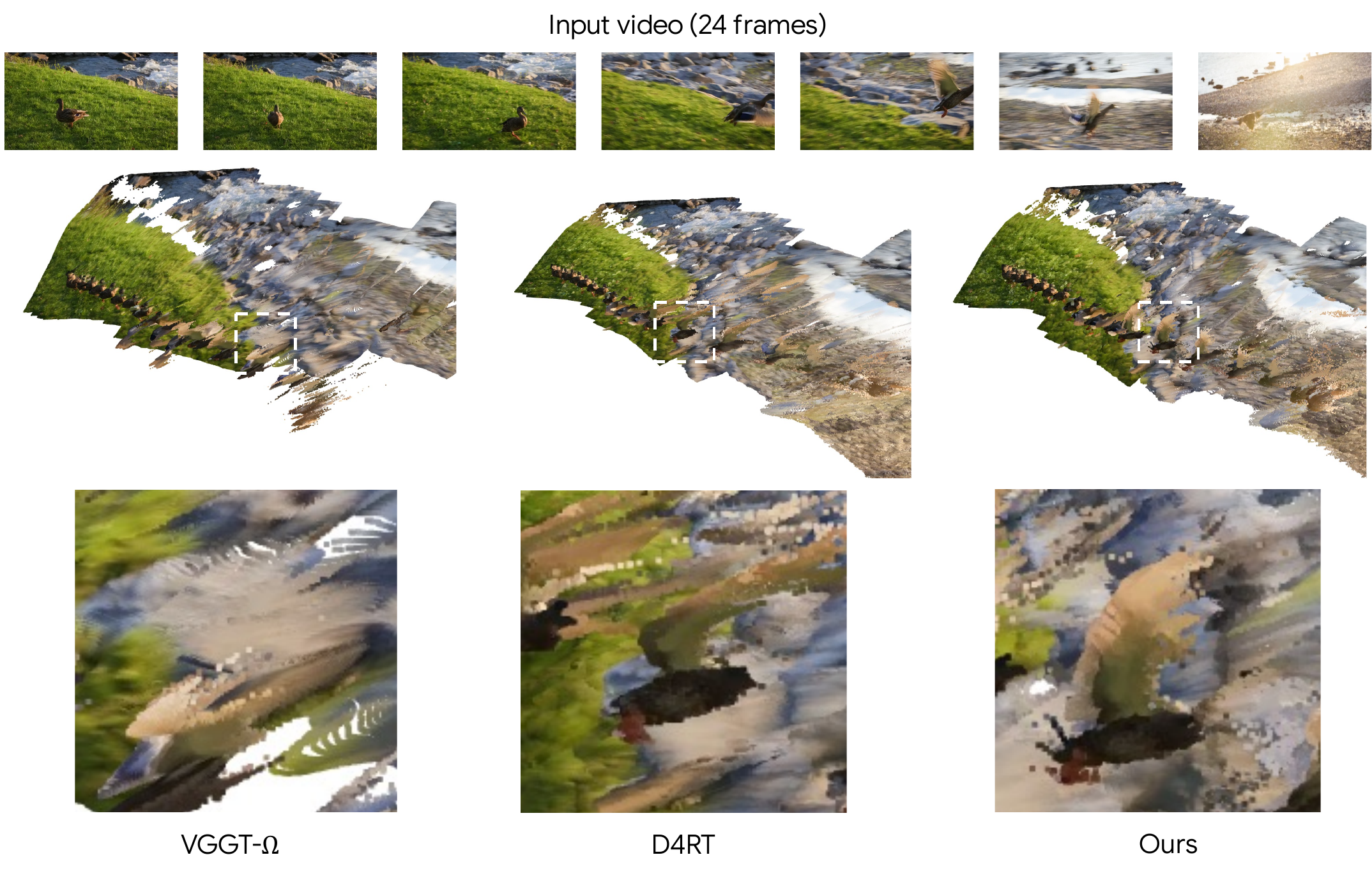}

  \caption{\textbf{Pointmap comparison on a fast-moving object.} Given a 24-frame video in which a duck takes off from the grass and flies away (top), we show the reconstructed pointmaps (middle) and zoom into the white dashed boxes (bottom). VGGT-$\Omega$ smears the bird into a streak, and D4RT recovers its body but loses most of the wing and smears later frames. Ours preserves the full silhouette, including the raised wing, showing that our method can capture small, fast-moving objects.}
  \label{fig:supp_moving}

  \vspace{15pt}

  \begin{minipage}[t]{0.50\textwidth}\vspace{0pt}
    \centering
    \captionof{table}{\textbf{Optical flow and 2D point tracking.} Optical flow on CVO (clean): end-point error (EPE, pixels) on all, visible and occluded pixels, and occlusion IoU. 2D tracking on TAP-Vid DAVIS (query-first): AJ, $<\!\delta^x_{avg}$ and occlusion accuracy (OA).}
    \label{tab:supp_flow}

    \footnotesize
    \setlength{\tabcolsep}{3pt}
    \adjustbox{max width=\linewidth}{%
    \begin{tabular}{lccccccc}
    \toprule
    \multirow{2}{*}{Method} & \multicolumn{4}{c}{Optical flow (CVO, clean)} & \multicolumn{3}{c}{2D tracking (TAP-Vid DAVIS)} \\
    \cmidrule(lr){2-5}\cmidrule(lr){6-8}
     & EPE-all$\downarrow$ & EPE-vis$\downarrow$ & EPE-occ$\downarrow$ & Occ.\ IoU$\uparrow$ & AJ$\uparrow$ & $<\!\delta^x_{avg}$$\uparrow$ & OA$\uparrow$ \\
    \midrule
    D4RT & \secondbest 3.36 & 2.64 & \secondbest 7.07 & \secondbest 0.628 & \best0.448 & \best0.578 & \best 0.997 \\
    \midrule
    \arrow{}-S & \best3.18 & \best2.51 & \best6.53 & \best0.635 & \secondbest 0.442 & \secondbest 0.575 & \best 0.997 \\
    \arrow{}-L & 3.37 & \secondbest 2.62 & 7.20 & 0.621 & 0.427 & 0.563 & \best 0.997 \\
    \bottomrule
    \end{tabular}}

  \end{minipage}\hfill
  \begin{minipage}[t]{0.47\textwidth}\vspace{0pt}
    \centering

    \includegraphics[width=\linewidth]{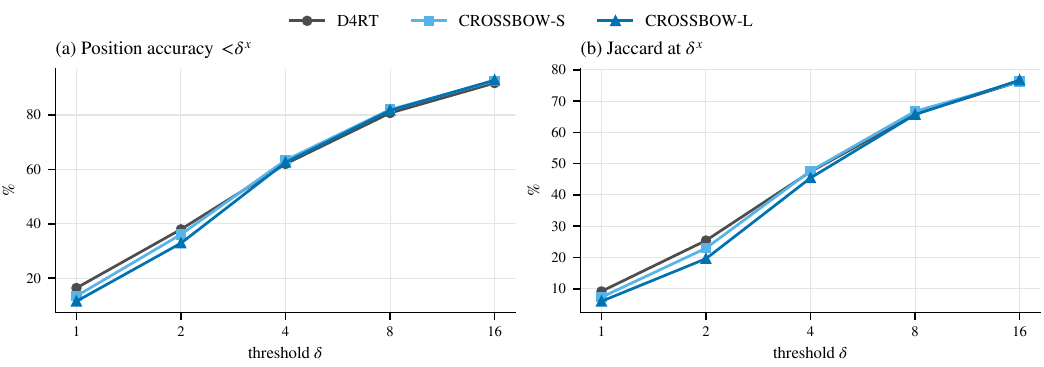}

    \captionof{figure}{\textbf{TAP-Vid DAVIS 2D tracking per threshold.} (a) Position
    accuracy and (b) Jaccard at threshold $\delta$
    for D4RT and both \arrow{} variants.}
    \label{fig:supp_tracking}
  \end{minipage}

  \vspace{15pt}

  \footnotesize
  \captionof{table}{\textbf{3D point tracking} on TAPVid-3D (minival split) in camera coordinates: average Jaccard (AJ) and APD$_{3D}$ on DriveTrack, ADT and Panoptic Studio, and on their union (All). ``w/ GT intrinsics'' lifts the 2D queries to 3D with the ground-truth intrinsics; ``w/o intrinsics'' uses no camera information. All models are evaluated with the same pipeline.}
  \label{tab:supp_tracking}
  \vspace{5pt}
  \setlength{\tabcolsep}{4pt}
  \adjustbox{max width=0.7\linewidth}{%
  \begin{tabular}{lcccccccccc}
  \toprule
  \multirow{3}{*}{Method} & \multicolumn{8}{c}{TAPVid-3D, w/ GT intrinsics} & \multicolumn{2}{c}{w/o intrinsics} \\
  \cmidrule(lr){2-9}\cmidrule(lr){10-11}
   & \multicolumn{2}{c}{DriveTrack} & \multicolumn{2}{c}{ADT} & \multicolumn{2}{c}{PStudio} & \multicolumn{2}{c}{All} & \multicolumn{2}{c}{All} \\
  \cmidrule(lr){2-3}\cmidrule(lr){4-5}\cmidrule(lr){6-7}\cmidrule(lr){8-9}\cmidrule(lr){10-11}
   & AJ$\uparrow$ & APD$_{3D}$$\uparrow$ & AJ$\uparrow$ & APD$_{3D}$$\uparrow$ & AJ$\uparrow$ & APD$_{3D}$$\uparrow$ & AJ$\uparrow$ & APD$_{3D}$$\uparrow$ & AJ$\uparrow$ & APD$_{3D}$$\uparrow$ \\
  \midrule
  D4RT & \best0.294 & \best0.397 & \best0.313 & \best0.416 & 0.380 & 0.507 & \best0.329 & \best0.440 & \best0.214 & \best0.287 \\
  \midrule
  \arrow{}-S & 0.281 & 0.382 & 0.303 & 0.403 & \best0.387 & \best0.514 & 0.324 & 0.433 & 0.210 & 0.282 \\
  \arrow{}-L & 0.280 & 0.382 & 0.295 & 0.392 & 0.369 & 0.496 & 0.315 & 0.423 & 0.192 & 0.260 \\
  \bottomrule
  \end{tabular}}
\end{figure}

\begin{figure}[t]
  \centering

  \includegraphics[width=\linewidth]{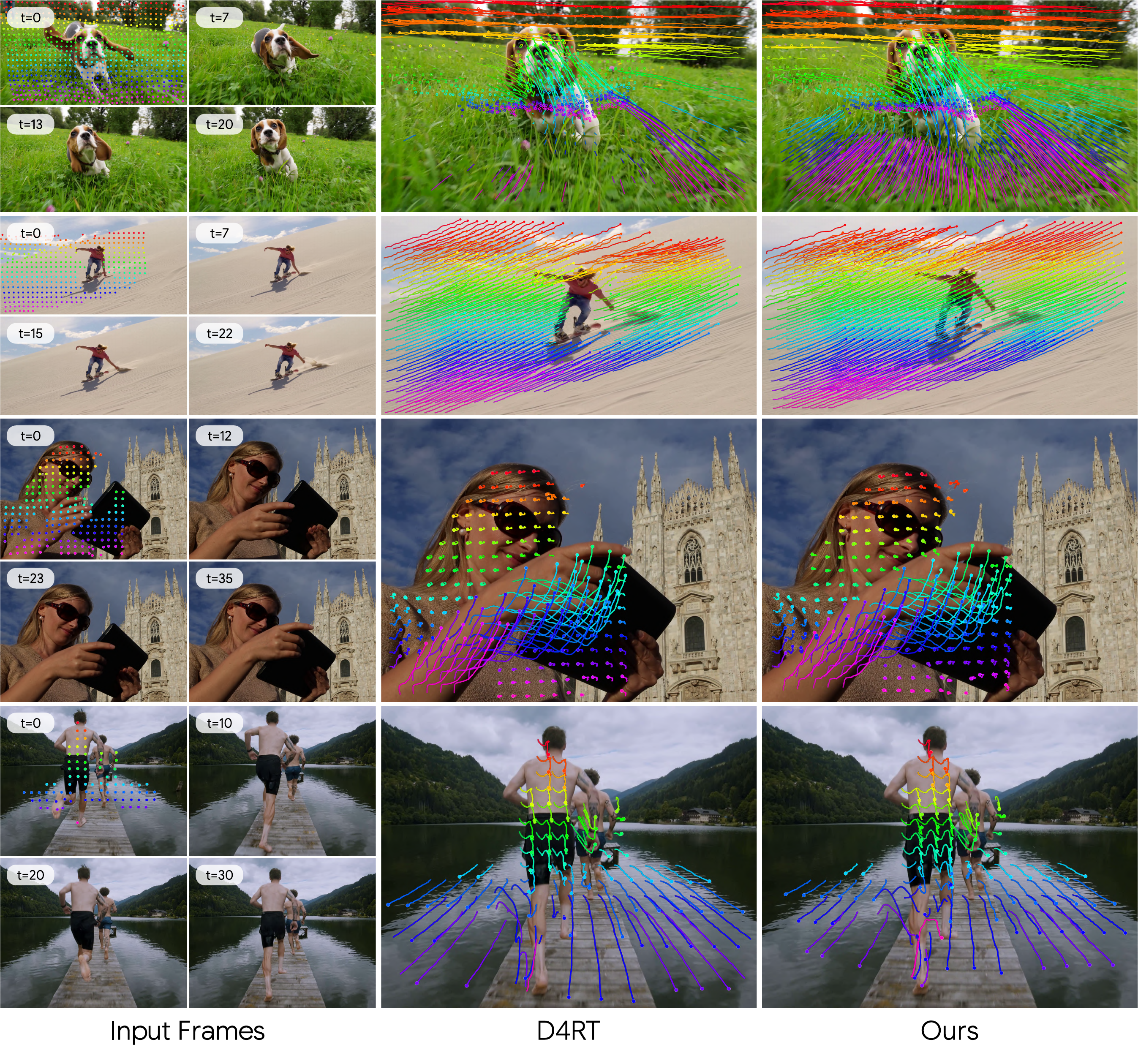}

    \caption{\textbf{Point tracking on in-the-wild videos.}
Input frames at several timesteps, with the query points shown on the first frame, and the tracks predicted by D4RT and \arrow{}.
\arrow{} keeps following parts with large and fast motion, such as \textcolor{magenta}{the heel of the running man} and \textcolor{purple}{the nearby grass in the first scene}, which D4RT loses.}
  \label{fig:supp_tracking_qual}

\end{figure}

\paragraph{Point tracking.}
On standard tracking benchmarks (\cref{tab:supp_tracking,tab:supp_flow}), both variants remain close to D4RT with an unchanged occlusion accuracy, and \arrow{}-S is the best model on Panoptic Studio, whose scenes are dominated by articulated human motion. A breakdown by threshold (\cref{fig:supp_tracking}) shows that both variants are more accurate than D4RT at thresholds of 4 pixels and above and less accurate only at the strictest thresholds, \ie, \arrow{} makes fewer large tracking errors. \cref{fig:supp_tracking_qual} illustrates this on in-the-wild videos, where \arrow{} keeps following parts with large and fast motion, such as the heel of the running man and the nearby grass in the first scene, while D4RT loses or drifts from many of these tracks. Overall, \arrow{} improves the geometry of D4RT while largely preserving its other capabilities.

\Needspace{11\baselineskip}
\section{Limitations and Future Work}
\label{sec:supp_limitations}
Although per-frame feature extraction scales linearly with the number of frames, its cost still grows with the resolution of each frame, which limits the resolution of the injected features for very large inputs. Because \arrow{} extracts high-resolution features independently per frame, extending this refinement to causal streaming reconstruction models is a natural direction for long-horizon video reconstruction.

%% file: supp_figures/pseudo_code.tex
\begin{algorithm}[t]
  \caption{\textbf{\arrow{} in a PyTorch-like style.} It wraps a frozen
  feed-forward reconstruction model with a transformer encoder
  (\texttt{base}) and a frozen 2D foundation model (\texttt{phi}); only the
  projection $W_p$ and the gated cross-attention layers are trained.}
  \label{alg:arrow}
\begin{lstlisting}[style=arrow]
# video: [T, 3, H, W], one clip at its native resolution $H\times W$ (no batch dimension, for clarity)
# base: frozen feed-forward reconstruction model
#   base.tokenize(x) -> z: [S, N, C_z], all tokens of S frame groups of $\tau$ consecutive frames each
#   base.blocks      -> encoder blocks $B_0, \dots, B_{L-1}$ (frame-wise or global attention)
#   base.readout(zs) -> representation $F$ read by the decoder (D4RT: last block and final norm)
#   base.decode(F, video, size) -> depth and point maps of the given size, as in the base model
# phi: frozen 2D foundation model $\Phi$
#   phi.patch_tokens(x, K) -> patch tokens of each block in $\mathcal{K}$: [T, M, C] (class and register tokens dropped)
# (h, w), (H2, W2): working resolution $h\times w$ of base, input resolution $H'\times W'$ of phi

class GatedCrossAttention(nn.Module):           # Eq. (4), one per injection block $l\in\mathcal{L}$
    def __init__(self, C_z, d, heads):
        self.ln_q, self.ln_kv = LayerNorm(C_z), LayerNorm(d)
        self.attn = MultiheadAttention(C_z, heads, kdim=d, vdim=d)
        self.alpha = Parameter(zeros(1))        # gate $\alpha_l=0$: no effect at the start of training
    def forward(self, z, G):                    # z: [S, N, C_z], G: [S, $\tau$M, d]
        q, kv = self.ln_q(z), self.ln_kv(G)     # the tokens of a frame group attend to its frames only
        return z + tanh(self.alpha) * self.attn(q, kv, kv)

class CROSSBOW(nn.Module):
    def __init__(self, base, phi, feat_blocks, inj_blocks, d, tau):
        self.base, self.phi = freeze(base), freeze(phi)
        self.feat_blocks, self.tau = feat_blocks, tau
        self.proj = Linear(len(feat_blocks) * phi.width, d)              # $W_p$, Eq. (3)
        self.inject = ModuleDict({str(l): GatedCrossAttention(base.width, d, base.heads)
                                  for l in inj_blocks})
    def encode(self, video):
        # 1) High-resolution features $G_t$, every frame independently (Eq. 3).
        with no_grad():
            feats = self.phi.patch_tokens(resize(video, (H2, W2)), self.feat_blocks)
        G = self.proj(cat(feats, dim=-1))                                # [T, M, d]
        G = G.view(len(video) // self.tau, -1, G.shape[-1])              # [S, $\tau$M, d]
        # 2) Frozen encoder at the working resolution, refined at the injection blocks (Eq. 2).
        z, zs = self.base.tokenize(resize(video, (h, w))), []           # [S, N, C_z]
        for l, block in enumerate(self.base.blocks):
            if str(l) in self.inject:                                    # $l\in\mathcal{L}$
                z = self.inject[str(l)](z, G)
            z = block(z)                                                 # frozen block $B_l$
            zs.append(z)
        return self.base.readout(zs)                                     # refined representation $\smash{\hat{F}}$
    def forward(self, video):                                            # $\smash{\hat{Y}=D_{H\times W}(\hat{F})}$
        return self.base.decode(self.encode(video), video, size=video.shape[-2:])

# Training: the objective of the base model, without high-resolution supervision.
model = CROSSBOW(base, phi, feat_blocks, inj_blocks, d, tau)
opt = AdamW(p for p in model.parameters() if p.requires_grad)     # $W_p$, cross-attentions, LNs, gates
for video, target in loader:
    loss = base.loss(model(video), target)
    loss.backward(); opt.step(); opt.zero_grad()
\end{lstlisting}
\end{algorithm}

%% file: supp_figures/tab_scaling.tex
\begin{table}[t]
  \centering
  \footnotesize
  \caption{\textbf{Resolution scaling.} Cost per 48-frame clip when the
  high-resolution input has $r\times r$ pixels: running the encoder of D4RT
  itself at $r\times r$ (its decoder then cross-attends to all tokens) vs.\
  \arrow{}, whose D4RT encoder and decoder stay at $256\times256$ while
  only the frame-wise DINOv3 sees $r\times r$. Time: time to reconstruct
  every pixel of every frame at the native $854\times480$ resolution.}
  \label{tab:supp_scaling}

  \begin{adjustbox}{max width=\linewidth}
  \begin{tabular}{r rrrr rrr rrr}
    \toprule
    & \multicolumn{4}{c}{D4RT, encoder at $r^2$}
    & \multicolumn{3}{c}{\arrow{}-S}
    & \multicolumn{3}{c}{\arrow{}-L} \\
    \cmidrule(lr){2-5}\cmidrule(lr){6-8}\cmidrule(l){9-11}
    $r$ & Tokens & Enc.\ TFLOPs & Enc.\ (ms) & Time (s)
    & Enc.\ TFLOPs & Enc.\ (ms) & Time (s)
    & Enc.\ TFLOPs & Enc.\ (ms) & Time (s) \\
    \midrule
    256 & 6{,}216 & 17.1 & 82 & 80.1 & 25.4 & 122 & 80.1 & 26.2 & 127 & 80.1 \\
    384 & 13{,}896 & 50.8 & 282 & 170.9 & 36.3 & 222 & 80.2 & 37.6 & 227 & 80.2 \\
    512 & 24{,}648 & 121.1 & 785 & 265.4 & 53.2 & 340 & 80.3 & 55.2 & 347 & 80.3 \\
    768 & 55{,}368 & 471.7 & 3{,}488 & 533.3 & 112.0 & 776 & 80.7 & 116.1 & 662 & 80.6 \\
    \bottomrule
  \end{tabular}
  \end{adjustbox}
\end{table}

%% file: main.bib
@String(CVPR= {IEEE Conf. Comput. Vis. Pattern Recog.})

@String(ICCV= {Int. Conf. Comput. Vis.})

@String(CVPR  = {CVPR})

@String(ICCV  = {ICCV})

@inproceedings{zhang2026efficiently,
  title={Efficiently reconstructing dynamic scenes one d4rt at a time},
  author={Zhang, Chuhan and Le Moing, Guillaume and Koppula, Skanda and Rocco, Ignacio and Momeni, Liliane and Xie, Junyu and Sun, Shuyang and Sukthankar, Rahul and Barral, Jo{\"e}lle K and Hadsell, Raia and others},
  booktitle={Proceedings of the IEEE/CVF Conference on Computer Vision and Pattern Recognition},
  pages={7382--7392},
  year={2026}
}

@inproceedings{wang2025vggt,
  title={Vggt: Visual geometry grounded transformer},
  author={Wang, Jianyuan and Chen, Minghao and Karaev, Nikita and Vedaldi, Andrea and Rupprecht, Christian and Novotny, David},
  booktitle={2025 IEEE/CVF Conference on Computer Vision and Pattern Recognition (CVPR)},
  pages={5294--5306},
  year={2025},
  organization={IEEE}
}

@inproceedings{wang2026vggtomega,
  title     = {{VGGT-$\Omega$}},
  author    = {Jianyuan Wang and Minghao Chen and Shangzhan Zhang and Nikita Karaev and Johannes Sch{\"o}nberger and Patrick Labatut and Piotr Bojanowski and David Novotny and Andrea Vedaldi and Christian Rupprecht},
  booktitle = {Proceedings of the IEEE/CVF Conference on Computer Vision and Pattern Recognition (CVPR)},
  year      = {2026}
}

@inproceedings{li2025megasam,
  title={Megasam: Accurate, fast, and robust structure and motion from casual dynamic videos},
  author={Li, Zhengqi and Tucker, Richard and Cole, Forrester and Wang, Qianqian and Jin, Linyi and Ye, Vickie and Kanazawa, Angjoo and Holynski, Aleksander and Snavely, Noah},
  booktitle={2025 IEEE/CVF Conference on Computer Vision and Pattern Recognition (CVPR)},
  pages={10486--10496},
  year={2025},
  organization={IEEE}
}

@inproceedings{keetha2026mapanything,
  title        = {{MapAnything}: Universal Feed-Forward Metric {3D} Reconstruction},
  author       = {Nikhil Keetha and Norman M\"uller and Johannes Sch\"onberger and Lorenzo Porzi and
                  Yuchen Zhang and Tobias Fischer and Arno Knapitsch and Duncan Zauss and
                  Ethan Weber and Nelson Antunes and Jonathon Luiten and Manuel Lopez-Antequera and 
                  Samuel Rota Bul\`o and Christian Richardt and Deva Ramanan and Sebastian Scherer and Peter Kontschieder},
  booktitle    = {International Conference on 3D Vision (3DV)},
  year         = {2026},
  organization = {IEEE}
}

@article{xiao2025spatialtrackerv2,
  title={Spatialtrackerv2: 3d point tracking made easy},
  author={Xiao, Yuxi and Wang, Jianyuan and Xue, Nan and Karaev, Nikita and Makarov, Yuri and Kang, Bingyi and Zhu, Xing and Bao, Hujun and Shen, Yujun and Zhou, Xiaowei},
  journal={arXiv preprint arXiv:2507.12462},
  year={2025}
}

@inproceedings{wang2026pi,
  title={$\pi^{3}$: Permutation-Equivariant Visual Geometry Learning},
  author={Wang, Yifan and Zhou, Jianjun and Zhu, Haoyi and Chang, Wenzheng and Zhou, Yang and Li, Zizun and Chen, Junyi and Pang, Jiangmiao and Shen, Chunhua and He, Tong},
  booktitle={International Conference on Learning Representations},
  volume={2026},
  pages={10481--10497},
  year={2026}
}

@article{lin2025depth,
  title={Depth anything 3: Recovering the visual space from any views},
  author={Lin, Haotong and Chen, Sili and Liew, Junhao and Chen, Donny Y and Li, Zhenyu and Shi, Guang and Feng, Jiashi and Kang, Bingyi},
  journal={arXiv preprint arXiv:2511.10647},
  year={2025}
}

@inproceedings{wang2024dust3r,
  title={Dust3r: Geometric 3d vision made easy},
  author={Wang, Shuzhe and Leroy, Vincent and Cabon, Yohann and Chidlovskii, Boris and Revaud, Jerome},
  booktitle={2024 IEEE/CVF Conference on Computer Vision and Pattern Recognition (CVPR)},
  pages={20697--20709},
  year={2024},
  organization={IEEE}
}

@inproceedings{leroy2024grounding,
  title={Grounding image matching in 3d with mast3r},
  author={Leroy, Vincent and Cabon, Yohann and Revaud, J{\'e}r{\^o}me},
  booktitle={European conference on computer vision},
  pages={71--91},
  year={2024},
  organization={Springer}
}

@inproceedings{liu2025slam3r,
  title={Slam3r: Real-time dense scene reconstruction from monocular rgb videos},
  author={Liu, Yuzheng and Dong, Siyan and Wang, Shuzhe and Yin, Yingda and Yang, Yanchao and Fan, Qingnan and Chen, Baoquan},
  booktitle={2025 IEEE/CVF Conference on Computer Vision and Pattern Recognition (CVPR)},
  pages={16651--16662},
  year={2025},
  organization={IEEE}
}

@inproceedings{chen2025long3r,
  title={Long3r: Long sequence streaming 3d reconstruction},
  author={Chen, Zhuoguang and Qin, Minghui and Yuan, Tianyuan and Liu, Zhe and Zhao, Hang},
  booktitle={2025 IEEE/CVF International Conference on Computer Vision (ICCV)},
  pages={5273--5284},
  year={2025},
  organization={IEEE}
}

@article{deng2025vggt,
  title={VGGT-Long: Chunk it, Loop it, Align it--Pushing VGGT's Limits on Kilometer-scale Long RGB Sequences},
  author={Deng, Kai and Ti, Zexin and Xu, Jiawei and Yang, Jian and Xie, Jin},
  journal={arXiv preprint arXiv:2507.16443},
  year={2025}
}

@article{shen2025fastvggt,
  title={Fastvggt: Training-free acceleration of visual geometry transformer},
  author={Shen, You and Zhang, Zhipeng and Qu, Yansong and Zheng, Xiawu and Ji, Jiayi and Zhang, Shengchuan and Cao, Liujuan},
  journal={arXiv preprint arXiv:2509.02560},
  year={2025}
}

@article{wu2026point3r,
  title={Point3r: Streaming 3d reconstruction with explicit spatial pointer memory},
  author={Wu, Yuqi and Zheng, Wenzhao and Zhou, Jie and Lu, Jiwen},
  journal={Advances in Neural Information Processing Systems},
  volume={38},
  pages={69675--69699},
  year={2026}
}

@inproceedings{zhuo2026streaming,
  title={Streaming visual geometry transformer},
  author={Zhuo, Dong and Zheng, Wenzhao and Guo, Jiahe and Wu, Yuqi and Zhou, Jie and Lu, Jiwen},
  booktitle={International Conference on Learning Representations},
  volume={2026},
  pages={88055--88072},
  year={2026}
}

@inproceedings{chen2026ttt3r,
  title={Ttt3r: 3d reconstruction as test-time training},
  author={Chen, Xingyu and Chen, Yue and Xiu, Yuliang and Geiger, Andreas and Chen, Anpei},
  booktitle={International Conference on Learning Representations},
  volume={2026},
  pages={50694--50718},
  year={2026}
}

@article{chen2026hd,
  title={HD-VGGT: High-Resolution Visual Geometry Transformer},
  author={Chen, Tianrun and Hu, Yuanqi and Han, Yidong and Xu, Hanjie and Ji, Deyi and Zhu, Qi and Yu, Chunan and Zhang, Xin and Chen, Cheng and Ding, Chaotao and others},
  journal={arXiv preprint arXiv:2603.27222},
  year={2026}
}

@article{mildenhall2021nerf,
  title={Nerf: Representing scenes as neural radiance fields for view synthesis},
  author={Mildenhall, Ben and Srinivasan, Pratul P and Tancik, Matthew and Barron, Jonathan T and Ramamoorthi, Ravi and Ng, Ren},
  journal={Communications of the ACM},
  volume={65},
  number={1},
  pages={99--106},
  year={2021},
  publisher={ACM New York, NY, USA}
}

@inproceedings{pumarola2021d,
  title={D-nerf: Neural radiance fields for dynamic scenes},
  author={Pumarola, Albert and Corona, Enric and Pons-Moll, Gerard and Moreno-Noguer, Francesc},
  booktitle={2021 IEEE/CVF Conference on Computer Vision and Pattern Recognition (CVPR)},
  pages={10313--10322},
  year={2021},
  organization={IEEE}
}

@inproceedings{wu20244d,
  title={4d gaussian splatting for real-time dynamic scene rendering},
  author={Wu, Guanjun and Yi, Taoran and Fang, Jiemin and Xie, Lingxi and Zhang, Xiaopeng and Wei, Wei and Liu, Wenyu and Tian, Qi and Wang, Xinggang},
  booktitle={2024 IEEE/CVF Conference on Computer Vision and Pattern Recognition (CVPR)},
  pages={20310--20320},
  year={2024},
  organization={IEEE}
}

@article{simeoni2025dinov3,
  title={Dinov3},
  author={Sim{\'e}oni, Oriane and Vo, Huy V and Seitzer, Maximilian and Baldassarre, Federico and Oquab, Maxime and Jose, Cijo and Khalidov, Vasil and Szafraniec, Marc and Yi, Seungeun and Ramamonjisoa, Micha{\"e}l and others},
  journal={arXiv preprint arXiv:2508.10104},
  year={2025}
}

@article{alayrac2022flamingo,
  title={Flamingo: a visual language model for few-shot learning},
  author={Alayrac, Jean-Baptiste and Donahue, Jeff and Luc, Pauline and Miech, Antoine and Barr, Iain and Hasson, Yana and Lenc, Karel and Mensch, Arthur and Millican, Katherine and Reynolds, Malcolm and others},
  journal={Advances in neural information processing systems},
  volume={35},
  pages={23716--23736},
  year={2022}
}

@inproceedings{darcet2024vision,
  title={Vision transformers need registers},
  author={Darcet, Timoth{\'e}e and Oquab, Maxime and Mairal, Julien and Bojanowski, Piotr},
  booktitle={International conference on learning representations},
  volume={2024},
  pages={2632--2652},
  year={2024}
}

@article{mur2015orb,
  title={ORB-SLAM: A versatile and accurate monocular SLAM system},
  author={Mur-Artal, Raul and Montiel, Jose Maria Martinez and Tardos, Juan D},
  journal={IEEE transactions on robotics},
  volume={31},
  number={5},
  pages={1147--1163},
  year={2015},
  publisher={IEEE}
}

@inproceedings{schonberger2016structure,
  title={Structure-from-motion revisited},
  author={Schonberger, Johannes L and Frahm, Jan-Michael},
  booktitle={Proceedings of the IEEE conference on computer vision and pattern recognition},
  pages={4104--4113},
  year={2016}
}

@inproceedings{saito2020pifuhd,
  title={Pifuhd: Multi-level pixel-aligned implicit function for high-resolution 3d human digitization},
  author={Saito, Shunsuke and Simon, Tomas and Saragih, Jason and Joo, Hanbyul},
  booktitle={2020 IEEE/CVF Conference on Computer Vision and Pattern Recognition (CVPR)},
  pages={81--90},
  year={2020},
  organization={IEEE}
}

@inproceedings{butler2012naturalistic,
  title={A naturalistic open source movie for optical flow evaluation},
  author={Butler, Daniel J and Wulff, Jonas and Stanley, Garrett B and Black, Michael J},
  booktitle={European conference on computer vision},
  pages={611--625},
  year={2012},
  organization={Springer}
}

@inproceedings{dai2017scannet,
  title={Scannet: Richly-annotated 3d reconstructions of indoor scenes},
  author={Dai, Angela and Chang, Angel X and Savva, Manolis and Halber, Maciej and Funkhouser, Thomas and Nie{\ss}ner, Matthias},
  booktitle={2017 IEEE conference on computer vision and pattern recognition (CVPR)},
  pages={2432--2443},
  year={2017},
  organization={IEEE}
}

@inproceedings{sturm2012benchmark,
  title={A benchmark for the evaluation of RGB-D SLAM systems},
  author={Sturm, J{\"u}rgen and Engelhard, Nikolas and Endres, Felix and Burgard, Wolfram and Cremers, Daniel},
  booktitle={2012 IEEE/RSJ international conference on intelligent robots and systems},
  pages={573--580},
  year={2012},
  organization={IEEE}
}

@inproceedings{palazzolo2019refusion,
  title={ReFusion: 3D reconstruction in dynamic environments for RGB-D cameras exploiting residuals},
  author={Palazzolo, Emanuele and Behley, Jens and Lottes, Philipp and Giguere, Philippe and Stachniss, Cyrill},
  booktitle={2019 IEEE/RSJ International Conference on Intelligent Robots and Systems (IROS)},
  pages={7855--7862},
  year={2019},
  organization={IEEE}
}

@article{gao2022monocular,
  title={Monocular dynamic view synthesis: A reality check},
  author={Gao, Hang and Li, Ruilong and Tulsiani, Shubham and Russell, Bryan and Kanazawa, Angjoo},
  journal={Advances in Neural Information Processing Systems},
  volume={35},
  pages={33768--33780},
  year={2022}
}

@inproceedings{schops2017multi,
  title={A multi-view stereo benchmark with high-resolution images and multi-camera videos},
  author={Schops, Thomas and Schonberger, Johannes L and Galliani, Silvano and Sattler, Torsten and Schindler, Konrad and Pollefeys, Marc and Geiger, Andreas},
  booktitle={Proceedings of the IEEE conference on computer vision and pattern recognition},
  pages={3260--3269},
  year={2017}
}

@inproceedings{wang20253d,
  title={3d reconstruction with spatial memory},
  author={Wang, Hengyi and Agapito, Lourdes},
  booktitle={2025 International Conference on 3D Vision (3DV)},
  pages={78--89},
  year={2025},
  organization={IEEE}
}

@inproceedings{zhang2025monst3r,
  title={Monst3r: A simple approach for estimating geometry in the presence of motion},
  author={Zhang, Junyi and Herrmann, Charles and Hur, Junhwa and Jampani, Varun and Cole, Forrester and Sun, Deqing and Yang, Ming-Hsuan and others},
  booktitle={International Conference on Learning Representations},
  volume={2025},
  pages={82863--82886},
  year={2025}
}

@inproceedings{chibane2020implicit,
  title={Implicit functions in feature space for 3d shape reconstruction and completion},
  author={Chibane, Julian and Alldieck, Thiemo and Pons-Moll, Gerard},
  booktitle={2020 IEEE/CVF conference on computer vision and pattern recognition (CVPR)},
  pages={6968--6979},
  year={2020},
  organization={IEEE}
}

@inproceedings{peng2020convolutional,
  title={Convolutional occupancy networks},
  author={Peng, Songyou and Niemeyer, Michael and Mescheder, Lars and Pollefeys, Marc and Geiger, Andreas},
  booktitle={European conference on computer vision},
  pages={523--540},
  year={2020},
  organization={Springer}
}

@article{han2026enhancing,
  title={Enhancing 3D Reconstruction for Dynamic Scenes},
  author={Han, Jisang and An, Honggyu and Jung, Jaewoo and Narihira, Takuya and Seo, Junyoung and Fukuda, Kazumi and Kim, Chaehyun and Hong, Sunghwan and Mitsufuji, Yuki and Kim, Seungryong},
  journal={Advances in Neural Information Processing Systems},
  volume={38},
  pages={1210--1234},
  year={2026}
}

@inproceedings{wang2025continuous,
  title={Continuous 3d perception model with persistent state},
  author={Wang, Qianqian and Zhang, Yifei and Holynski, Aleksander and Efros, Alexei A and Kanazawa, Angjoo},
  booktitle={2025 IEEE/CVF Conference on Computer Vision and Pattern Recognition (CVPR)},
  pages={10510--10522},
  year={2025},
  organization={IEEE}
}

@inproceedings{miangoleh2021boosting,
  title={Boosting monocular depth estimation models to high-resolution via content-adaptive multi-resolution merging},
  author={Miangoleh, S Mahdi H and Dille, Sebastian and Mai, Long and Paris, Sylvain and Aksoy, Yagiz},
  booktitle={Proceedings of the IEEE/CVF Conference on Computer Vision and Pattern Recognition},
  pages={9685--9694},
  year={2021}
}

@inproceedings{li2024patchfusion,
  title={Patchfusion: An end-to-end tile-based framework for high-resolution monocular metric depth estimation},
  author={Li, Zhenyu and Bhat, Shariq Farooq and Wonka, Peter},
  booktitle={2024 IEEE/CVF Conference on Computer Vision and Pattern Recognition (CVPR)},
  pages={10016--10025},
  year={2024},
  organization={IEEE}
}

@inproceedings{bochkovskiy2025depth,
  title={Depth pro: Sharp monocular metric depth in less than a second},
  author={Bochkovskiy, Alexey and Delaunoy, Ama{\"e}l and Germain, Hugo and Santos, Marcel and Zhou, Yichao and Richter, Stephan and Koltun, Vladlen},
  booktitle={International Conference on Learning Representations},
  volume={2025},
  pages={75602--75637},
  year={2025}
}

@inproceedings{fu2024featup,
  title={Featup: A model-agnostic framework for features at any resolution},
  author={Fu, Stephanie and Hamilton, Mark and Brandt, Laura E and Feldmann, Axel and Zhang, Zhoutong and Freeman, William},
  booktitle={International Conference on Learning Representations},
  volume={2024},
  pages={45324--45350},
  year={2024}
}

@inproceedings{wimmer2026anyup,
  title={Anyup: Universal feature upsampling},
  author={Wimmer, Thomas and Truong, Prune and Rakotosaona, Marie-Julie and Oechsle, Michael and Tombari, Federico and Schiele, Bernt and Lenssen, Jan Eric},
  booktitle={International Conference on Learning Representations},
  volume={2026},
  pages={140700--140720},
  year={2026}
}

@inproceedings{ranftl2021vision,
  title={Vision transformers for dense prediction},
  author={Ranftl, Ren{\'e} and Bochkovskiy, Alexey and Koltun, Vladlen},
  booktitle={2021 IEEE/CVF International Conference on Computer Vision (ICCV)},
  pages={12159--12168},
  year={2021},
  organization={IEEE}
}

@article{eigen2014depth,
  title={Depth map prediction from a single image using a multi-scale deep network},
  author={Eigen, David and Puhrsch, Christian and Fergus, Rob},
  journal={Advances in neural information processing systems},
  volume={27},
  year={2014}
}

@inproceedings{shotton2013scene,
  title={Scene coordinate regression forests for camera relocalization in RGB-D images},
  author={Shotton, Jamie and Glocker, Ben and Zach, Christopher and Izadi, Shahram and Criminisi, Antonio and Fitzgibbon, Andrew},
  booktitle={Proceedings of the IEEE conference on computer vision and pattern recognition},
  pages={2930--2937},
  year={2013}
}

@inproceedings{perazzi2016benchmark,
  title={A benchmark dataset and evaluation methodology for video object segmentation},
  author={Perazzi, Federico and Pont-Tuset, Jordi and McWilliams, Brian and Van Gool, Luc and Gross, Markus and Sorkine-Hornung, Alexander},
  booktitle={Proceedings of the IEEE conference on computer vision and pattern recognition},
  pages={724--732},
  year={2016}
}

@inproceedings{assran2023self,
  title={Self-supervised learning from images with a joint-embedding predictive architecture},
  author={Assran, Mahmoud and Duval, Quentin and Misra, Ishan and Bojanowski, Piotr and Vincent, Pascal and Rabbat, Michael and LeCun, Yann and Ballas, Nicolas},
  booktitle={2023 IEEE/CVF Conference on Computer Vision and Pattern Recognition (CVPR)},
  pages={15619--15629},
  year={2023},
  organization={IEEE}
}
